%% file: arxiv_main.tex
\documentclass[10pt,twocolumn,letterpaper]{article}

\usepackage[pagenumbers]{cvpr}      

\PassOptionsToPackage{pagebackref,breaklinks,colorlinks,allcolors=cvprblue}{hyperref}
\input{preamble}

\definecolor{cvprblue}{rgb}{0.21,0.49,0.74}

\def\confName{CVPR}
\def\confYear{2027}

\title{What the Final Model Hides: Identifying the Stability Gap in Machine Unlearning}

\author{
    Dominik Galus$^{1}$ \quad
    Gido M. van de Ven$^{2}$ \quad
    Przemysław Spurek$^{3,}$$^4$ \quad
    Patryk Krukowski$^3$ \\
    $^{1}$Wrocław University of Science and Technology \\
    $^{2}$University of Groningen \\
    $^{3}$Jagiellonian University \\
    $^{4}$IDEAS Research Institute \\
}

\begin{document}
\makeatletter
\twocolumn[{%
  \@maketitle
  \vspace{-1.5em}
  \begin{center}
    \includegraphics[width=\textwidth]{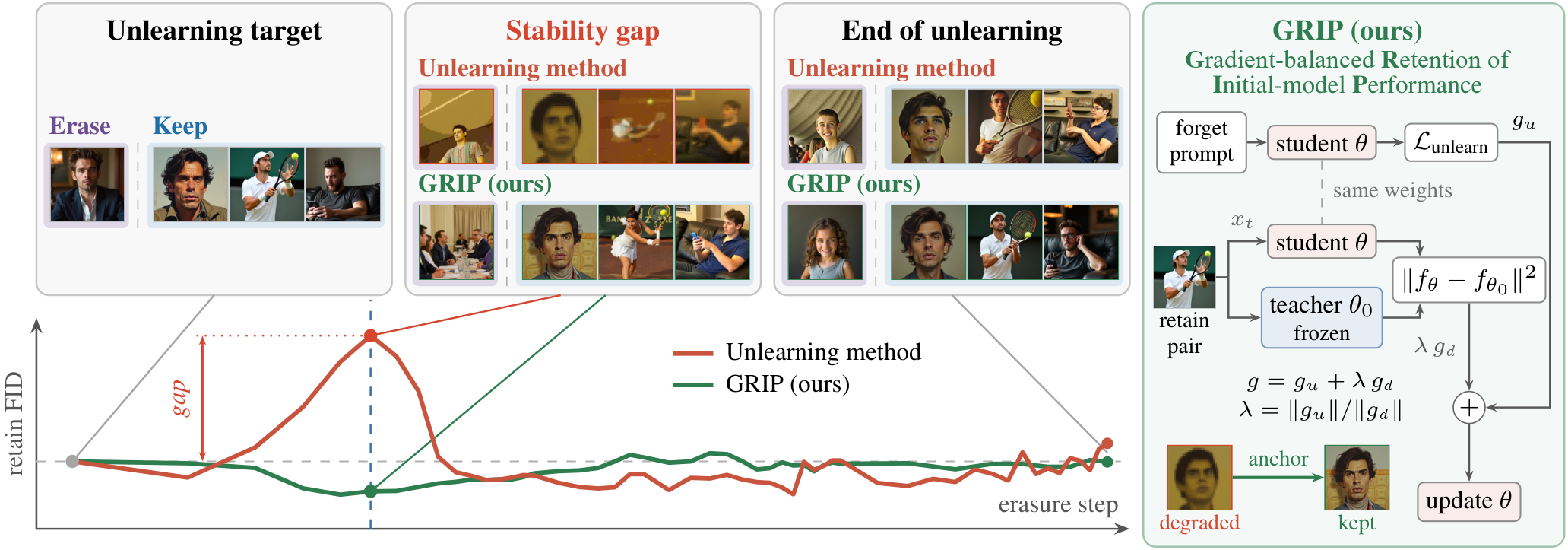}
  \end{center}
  \vspace{-0.6em}
    \captionof{figure}{\textbf{Unlearning can temporarily disrupt retained knowledge, even when performance recovers by the end of the process.} 
Concept erasure of 100 celebrities using the ESD unlearning method on the FLUX.1-dev text-to-image model. \emph{Top:} images in each row share the same prompt and initial noise. \emph{Bottom:} retain FID throughout unlearning. Without mitigation, generated images of retain concepts become severely degraded, appearing blurred or pixelated at the peak of the stability gap. 
Their quality then gradually recovers. \emph{Right:} GRIP (our method) uses a frozen copy of the original model as a teacher to adaptively guide the updated model on retain examples, preventing temporary degradation while maintaining effective forgetting. Both methods produce similar final images, showing that the stability gap remains hidden when evaluating only the final model.
}
  \label{fig:teaser}
  \vspace{1.2em}
}]
\makeatother
\input{sec/0_abstract}    
\input{sec/1_intro}
\input{sec/2_related_works}
\input{sec/3_preliminaries}
\input{sec/4_method}
\input{sec/5_experiments}
\input{sec/6_conclusions}

\section*{Acknowledgments}
Calculations have been carried out in Wroc{\l}aw Centre for Networking and
Supercomputing (\url{http://www.wcss.pl}), grant No.~hpc-danbor2008-1756464546.

{
    \small
    \bibliographystyle{ieeenat_fullname}
    \bibliography{arxiv}
}

\input{sec/X_suppl}

\end{document}

%% file: preamble.tex
\usepackage{url}
\usepackage{graphicx}

\usepackage{algorithm}
\usepackage{algpseudocode}

\usepackage{booktabs}
\usepackage{multirow}
\usepackage{booktabs}
\usepackage{siunitx}
\usepackage[table]{xcolor}
\definecolor{sev}{HTML}{C0392B}     
\definecolor{hdr}{HTML}{DCE6F1}     
\usepackage{hyperref}

\definecolor{sev}{HTML}{C0392B}   
\definecolor{hdr}{HTML}{DCE6F1}   
\renewcommand{\topfraction}{0.9}
\renewcommand{\dbltopfraction}{0.9}
\renewcommand{\bottomfraction}{0.8}
\renewcommand{\textfraction}{0.07}
\renewcommand{\floatpagefraction}{0.8}
\renewcommand{\dblfloatpagefraction}{0.8}
\providecommand{\pmsd}[1]{{\scriptsize\textcolor{black!75}{$\pm$#1}}}
\definecolor{gripshade}{HTML}{E3F0E8}
\newcommand{\rng}[1]{{\scriptsize\textcolor{black!55}{#1}}}

\usepackage{microtype}



%% file: sec/0_abstract.tex
\begin{abstract}
Machine unlearning aims to make a trained model forget selected information while preserving everything else it has learned. However, evaluating only the final model can overlook an important aspect of the unlearning process. We uncover the stability gap in machine unlearning: a phenomenon in which information that should be preserved is temporarily disrupted during unlearning, only to be recovered later. This raises a fundamental question: why should a model have to relearn what it was never supposed to forget? We hypothesize that such disruptions not only compromise knowledge preservation but may also slow convergence to the desired unlearned state. We show that the stability gap is pervasive across both discriminative and generative models, exposing a consistent property of current unlearning approaches. To address this issue, we propose \textit{Gradient-balanced Retention of Initial-model Performance (GRIP)}, a method that preserves retained knowledge throughout unlearning, reducing transient performance degradation and the number of updates needed to achieve the desired unlearning outcome. We also introduce metrics that capture performance changes throughout unlearning, revealing failures overlooked by conventional endpoint evaluations.
\footnote{The code repository is available here: \href{https://github.com/Dominik-Galus/GRIP}{https://github.com/Dominik-Galus/GRIP}.}
\end{abstract}

%% file: sec/1_intro.tex
\section{Introduction}
\label{sec:intro}

\begin{figure*}[!tb]
  \centering
  \includegraphics[width=\linewidth]{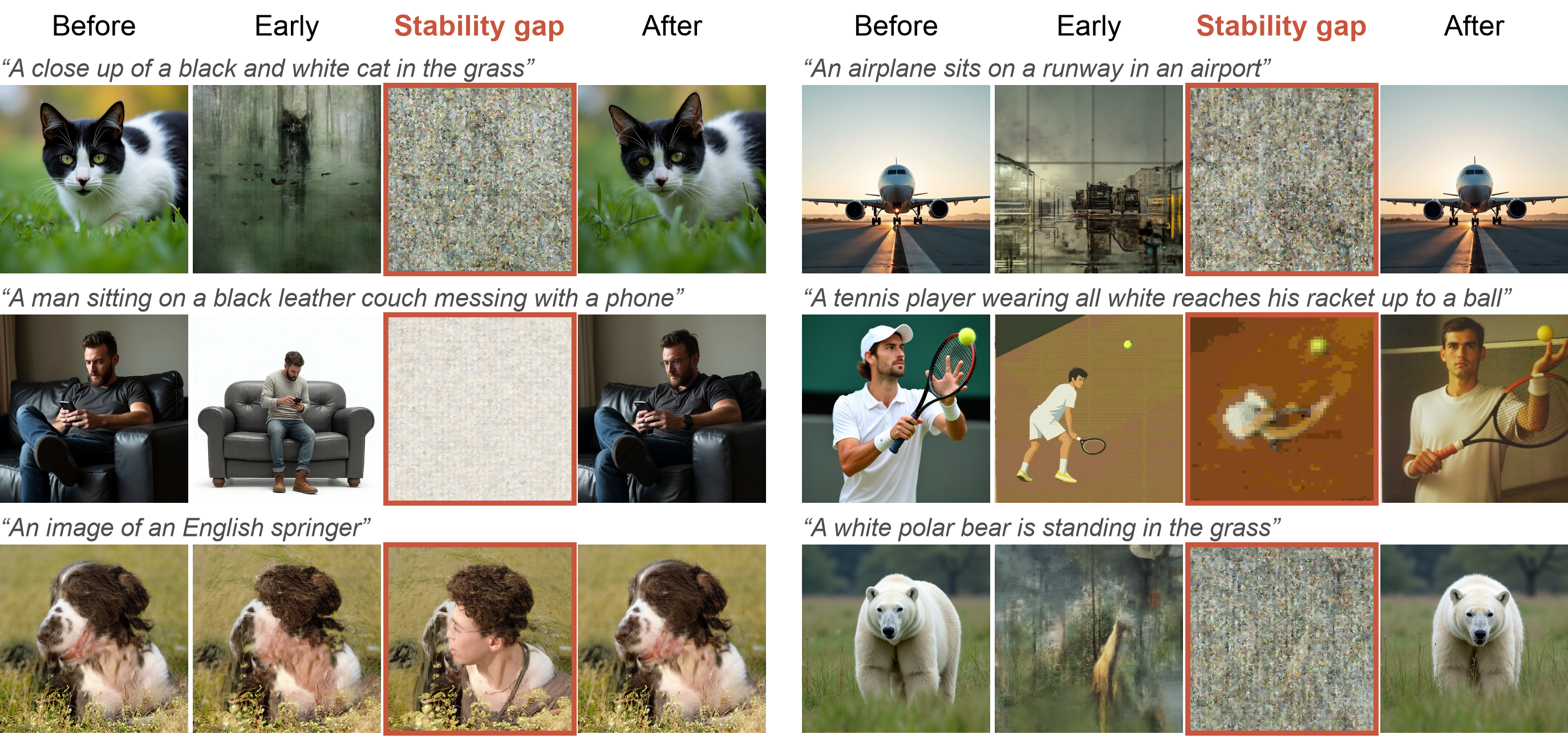}
    \caption{\textbf{Generated images of retain concepts degrade severely during unlearning, but recover by its end.}
Each strip shows images generated from a prompt unrelated to the unlearning target, using the same initial noise at four stages: before unlearning, very early in training, at the peak of the stability gap, and at the end of the unlearning. Without mitigation, generation quality deteriorates sharply at the gap (red frames), with images becoming heavily distorted, but gradually recovers, often returning to an image nearly identical to the initial one. Prompts are drawn from UnHype (cat, airplane, and polar bear: erasing 100 celebrities; man on couch: erasing the car class on COCO) and ESD-x (tennis player: erasing 100 celebrities; English springer: erasing the church class on Imagenette).}
  \label{fig:panel}
\end{figure*}

\begin{figure*}
    \centering
    \includegraphics[width=1\linewidth]{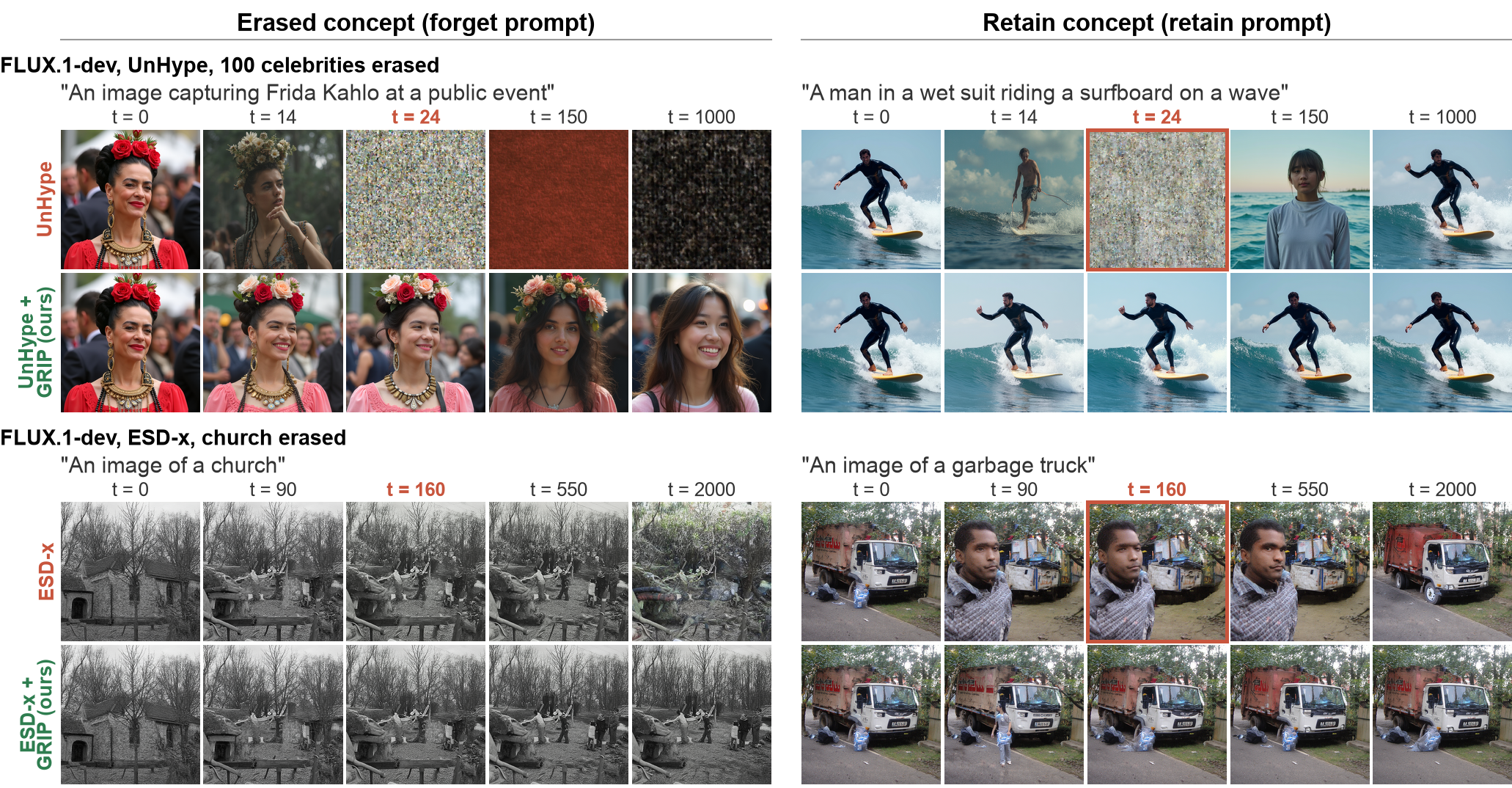}
    \caption{\textbf{Erased and retained prompts throughout unlearning on FLUX.1-dev.}
Each block compares a base method (top row) with its GRIP-enhanced variant (bottom row) after $t$ gradient steps, using the same prompt and initial noise in both rows. \emph{Left}: forget prompt. \emph{Right}: retain prompt. The initial model is shown at $t=0$. Top: UnHype erasing 100 celebrities, with a COCO retain prompt. \emph{Bottom}: ESD-x erasing \emph{church} on Imagenette, with a retain prompt depicting a different class. Red marks the stability-gap peak, corresponding to the highest retain FID without GRIP. Without GRIP, retained generations deteriorate: UnHype produces noise, while ESD-x replaces the garbage truck with an unrelated subject. GRIP preserves the retained generations while maintaining erasure of the target identity and \emph{church}.}
    \label{fig:with_grip}
\end{figure*}



Machine unlearning aims to remove the influence of selected training data or concepts from a trained model while preserving its remaining knowledge~\cite{cao2015towards,bourtoule2021machine,Nguyen2022ASO}. This capability is increasingly important as models are deployed in settings where previously learned information may need to be removed due to privacy requirements, copyright restrictions~\cite{Carlini2023ExtractingTD,Somepalli2022DiffusionAO,kumari2023conceptablation}, safety concerns~\cite{schramowski2023safe,li2024wdmp}, or changing user preferences. Unlike conventional training, unlearning must satisfy two competing objectives. It must effectively eliminate the influence of targeted information while avoiding unintended changes to everything else the model has learned~\cite{jia2023model,fan2024salun,zhao2024whatmakes}. A successful unlearning procedure should therefore not only remove the targeted information but also preserve the model's original capabilities.

A growing body of work addresses machine unlearning through optimization-based approaches~\cite{graves2021amnesiac,thudi2022unrolling,kurmanji2023scrub,jia2023model}, parameter updates~\cite{golatkar2020eternal,foster2024fast,fan2024salun}, gradient manipulation~\cite{hoang2024learn,huang2024unified}, and specialized training objectives~\cite{chundawat2023bad,chen2023boundary,zhang2024negative}. More recently, these techniques have been extended to large generative models, particularly text-to-image diffusion models, where unlearning aims to remove specific visual concepts while retaining general generation capabilities~\cite{gandikota2023erasing,kumari2023conceptablation,gandikota2024unified,zhang2024defensive,lyu2024one,lu2024mace,gao2025eraseanything}. Despite substantial progress, most evaluation protocols focus only on the \emph{final} unlearned model, assessing whether the target information has been removed and whether non-target performance has been preserved. However, this leaves an important question unanswered: what happens to the information that should be preserved \emph{during} unlearning?

We find that this information can be severely disrupted, even when the final model eventually recovers its original performance. We call this phenomenon the \textit{stability gap}, drawing a connection to similar observations in continual learning~\cite{delange2023continual,kamath2024expanding,hess2024two}. In other words, a model may temporarily forget far more than intended, only to relearn that information through subsequent updates. Consequently, two methods that produce equally successful final models may behave substantially differently during unlearning. Although some prior work monitors model utility during unlearning, primarily for checkpoint selection or identifying irreversible performance collapse~\cite{zhang2024negative,mavrothalassitis2025ascent}, temporary performance degradation followed by recovery remains largely unexplored.

The impact of the stability gap is greater than a temporary performance loss. Unnecessarily disrupting retained knowledge likely introduces additional optimization work, forcing the model to recover capabilities that should never have been lost. Consequently, unlearning may require substantially more updates to reach its desired outcome, while the model's performance remains degraded throughout. This connection between stability and efficiency has also been observed in continual learning, where preventing unnecessary performance degradation can accelerate adaptation to new tasks~\cite{harun2024overcoming,guo2025efficient}. These observations motivate a broader perspective on machine unlearning in which preserving knowledge throughout the unlearning process and preserving it in the final model are both important objectives. 

We investigate the stability gap across discriminative and generative models, considering image classification and text-to-image concept erasure. Our experiments show that the phenomenon occurs across different architectures and unlearning approaches, and that the observed degradation reflects genuine changes in model behavior rather than evaluation noise. The impact of the stability gap on representations of retain concepts is illustrated in \cref{fig:panel}. To systematically characterize this phenomenon, we introduce metrics that quantify the magnitude and duration of transient retention degradation, as well as the extent of subsequent recovery. These metrics expose important aspects of unlearning that remain hidden when evaluating only the final model.

To mitigate the stability gap, we propose \emph{Gradient-balanced Retention of Initial-model Performance (GRIP)}. An overview of GRIP is provided in \cref{fig:teaser}. GRIP distills the outputs of the frozen initial model on stored retain data, dynamically balancing the distillation gradient against the unlearning gradient. It can be incorporated into existing unlearning methods by augmenting their original objectives with GRIP's adaptive distillation term, while retaining their forgetting objectives and optimizers. We evaluate GRIP in both image classification and text-to-image generation, including experiments with Stable Diffusion v1.5~\cite{rombach2022ldm} and FLUX.1-dev~\cite{flux2024,labs2025flux1kontextflowmatching}. Our results show that GRIP substantially reduces transient retention degradation, without weakening final forgetting, and appears to reduce the number of updates needed to reach a good balance between forgetting and retention, at modest additional computational overhead (see \cref{tab:update_cost} and \cref{tab:compute} in the Appendix).

The main contributions of this work are:
\begin{enumerate}
\item We identify and characterize the \textit{stability gap} in machine unlearning, revealing that information intended to be preserved can be severely disrupted during unlearning, even when the final model exhibits little or no degradation.

\item We introduce metrics that characterize the evolution of model performance throughout unlearning, providing a more comprehensive perspective than conventional endpoint-based evaluation. We investigate the phenomenon across discriminative and generative models, demonstrating its prevalence across different architectures and unlearning approaches.

\item We propose a general method that can be seamlessly combined with existing unlearning approaches. By mitigating the stability gap, it preserves retained representations throughout unlearning and reduces the number of updates needed to obtain a model that successfully removes the target concept while maintaining previously acquired knowledge, as demonstrated in our experiments.

\end{enumerate}

%% file: sec/2_related_works.tex
\section{Related Works}
\label{sec:related_works}

Machine unlearning aims to remove selected training data or concepts from a trained model without retraining it from scratch~\cite{bourtoule2021machine,Nguyen2022ASO}. Existing approaches include exact methods based on training-data sharding~\cite{bourtoule2021machine}, certified methods that bound the difference from retraining without the target data~\cite{guo2020certified,sekhari2021remember,koloskova2025certified,miksa2026barrierboundedactivationregions}, and approximate methods that directly modify model parameters. The latter range from Fisher-based perturbations, gradient ascent, and random relabeling to distillation and updates restricted to selected parameters or subspaces~\cite{golatkar2020eternal,thudi2022unrolling,graves2021amnesiac,chundawat2023bad,fan2024salun,sendera2025semu}. Other approaches address conflicts between forgetting and retention through gradient projection, retain-loss geometry, or gradient alignment~\cite{hoang2024learn,huang2024unified,wu2025munba,patel2025learning}.

Unlearning has also been extended to text-to-image generative models, where methods aim to suppress specific visual concepts. Erasing Stable Diffusion (ESD)~\cite{gandikota2023erasing} steers the model's predictions away from the target concept, while Forget-Me-Not~\cite{zhang2024forgetmenot} suppresses concept-related activations in cross-attention layers. Other approaches use surrogate concepts or safe anchors~\cite{heng2023selective,kumari2023conceptablation}, constrained optimization or preference learning~\cite{wu2025erasing,park2024direct}, and lightweight adapters or concept-specific LoRA modules to reduce fine-tuning costs~\cite{lyu2024one,huang2024receler,lu2024mace}. UnHype~\cite{wojcik2026unhype} further generates LoRA weights from CLIP embeddings using a hypernetwork. Recent work extends concept erasure to rectified-flow transformers such as FLUX~\cite{liu2023rectified,lipman2023flow,flux2024}, exploring alternating erasure and preservation updates, velocity steering, and direct optimization of generated images~\cite{gao2025eraseanything,grebe2026gem}.

Despite this progress, evaluation largely focuses on the final unlearned model, measuring forgetting and retention through classification accuracy, membership inference, similarity to retrained models, or generation quality on unrelated prompts~\cite{jia2023model,triantafillou2024makingprogressunlearningfindings,gandikota2023erasing,lu2024mace,zhang2024defensive}. Other studies reveal that non-target concepts can degrade, erased concepts may only be avoided rather than removed, and forgotten content can reappear through optimized prompts or subsequent fine-tuning~\cite{amara2025erasing,lu2025concepts,pham2024circumventing,george2025illusion}. Yet, how retained knowledge evolves throughout unlearning remains largely unexplored.

The \emph{stability gap}, first identified in continual learning by De Lange~\etal~\cite{delange2023continual}, describes a transient performance drop on previously learned tasks followed by gradual recovery. Although subsequent work has explored ways to mitigate this phenomenon~\cite{soutif2023improving,harun2024overcoming,rodriguez2026dynamic}, its occurrence in machine unlearning has not been investigated. Unlike continual learning, unlearning must selectively remove target information while preserving all other acquired knowledge. We investigate this phenomenon across discriminative and generative models, tracking both classification performance and the quality of images generated from retain concepts.

Preserving retained knowledge is also an explicit objective of existing unlearning methods, which employ distillation, retain losses, output matching, or parameter constraints~\cite{chundawat2023bad,kurmanji2023scrub,fan2024salun,lyu2024one,zhang2024defensive,park2024direct,lee2026continual}. We propose GRIP, which adds a distillation term matching the frozen initial model's outputs on held-out retain examples. Dynamically balanced against the unlearning gradient, this distillation term mitigates transient retention degradation without modifying the original forgetting objective.

%% file: sec/3_preliminaries.tex
\section{Preliminaries on machine unlearning}\label{sec:preliminaries}


\begin{figure*}[h]
  \centering
  \includegraphics[width=\textwidth]{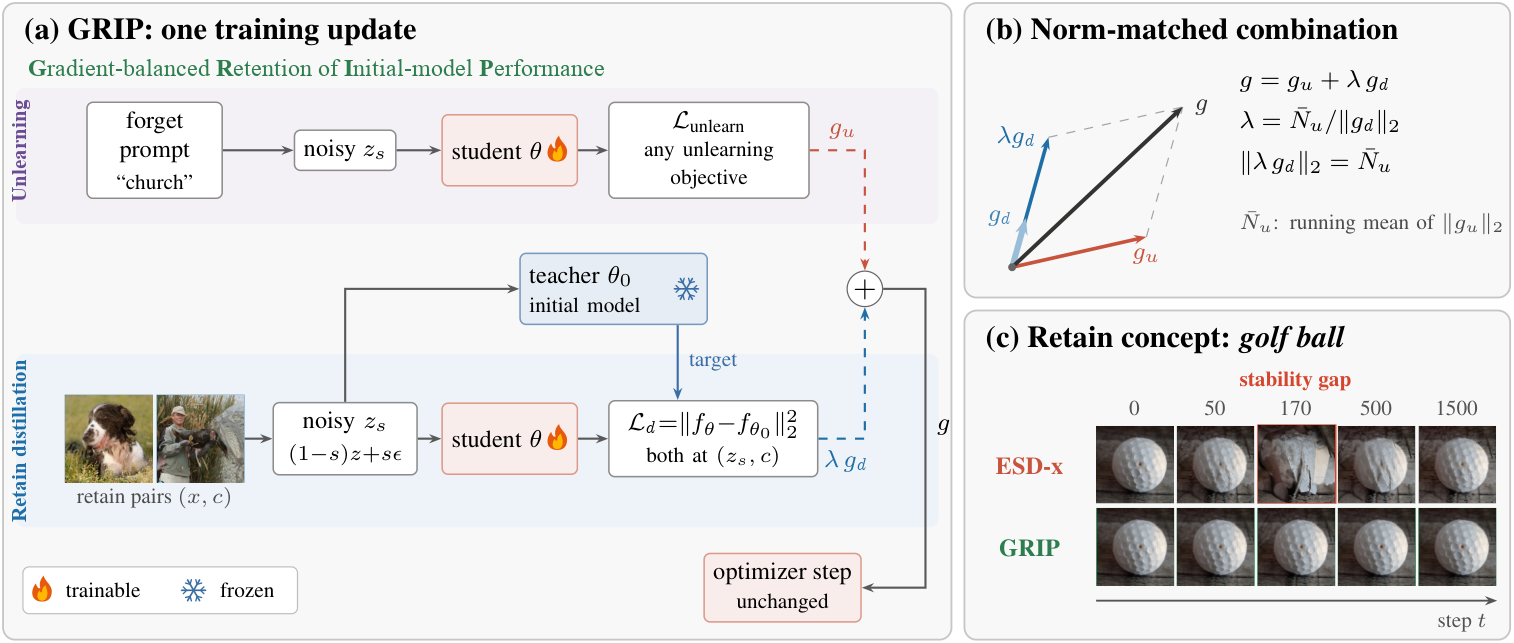}
  \caption{\textbf{GRIP: Gradient-balanced Retention of Initial-model Performance.}
\textbf{(a)} GRIP augments the base unlearning objective with an adaptive distillation term while keeping its optimizer unchanged. Held-out retain image--caption pairs $(x,c)$ are encoded and noised to obtain~$z_s$. The student $\theta$ matches the predictions of the frozen initial model $\theta_0$. The two losses yield gradients $g_u$ and $g_d$, which are combined before the optimizer step.
\textbf{(b)} The distillation gradient $g_d$ is rescaled to the running average magnitude of the unlearning gradient $g_u$, such that: $g=g_u+\lambda g_d$, where $\lambda=\bar N_u/\|g_d\|_2$ and $\bar N_u$ tracks $\|g_u\|_2$.
\textbf{(c)} Erasing \emph{church} from FLUX.1-dev with ESD-x. Both rows use the same prompt and initial noise. Without GRIP, the retain concept \emph{golf ball} degrades at the stability-gap peak before recovering; GRIP preserves it throughout unlearning.}
  \label{fig:method}
\end{figure*}

\paragraph{Image classification.}
Let $\mathcal{D}=\{(x_i,y_i)\}_{i=1}^{N}$ be a training set and $\theta_0$ the parameters of a classifier trained on it. Machine unlearning aims to remove the influence of a forget set $\mathcal{D}_f\subseteq\mathcal{D}$ while preserving knowledge from the retain set $\mathcal{D}_r=\mathcal{D}\setminus\mathcal{D}_f$. The ideal reference is a model retrained from scratch on $\mathcal{D}_r$, but this incurs the full training cost. Practical methods instead obtain an unlearned model $\theta_u$ by updating $\theta_0$, using $\mathcal{D}_f$ and optionally $\mathcal{D}_r$.

Two common settings are \emph{class-wise forgetting}, where $\mathcal{D}_f$ contains all examples from selected classes, and \emph{random-subset forgetting}, where it is a uniformly sampled fraction of the training set that preserves the class distribution. Most approximate unlearning methods fine-tune $\theta_0$ using a combination of forgetting and retention losses:
\begin{equation}
  \mathcal{L}_{\text{unlearn}}(\theta)
  =
  \mathcal{L}_f(\theta;\mathcal{D}_f)
  +\alpha\,\mathcal{L}_{\text{ret}}(\theta;\mathcal{D}_r),
  \label{eq:mu_objective}
\end{equation}
where $\alpha\geq 0$ controls the retention term. The forgetting loss~$\mathcal{L}_f$ may use gradient ascent~\cite{thudi2022unrolling} or random relabeling~\cite{graves2021amnesiac}, potentially restricting updates to salient parameters~\cite{fan2024salun}. The retention loss $\mathcal{L}_{\text{ret}}$ typically uses cross-entropy or distillation from the original model~\cite{kurmanji2023scrub}.

Forgetting is measured by the forget accuracy $\mathcal{A}_f(\theta_u)$, usually reported as the unlearning accuracy $\mathrm{UA}=1-\mathcal{A}_f(\theta_u)$, and by membership inference attacks (MIA)~\cite{jia2023model}; retention by the retain accuracy $\mathrm{RA}=\mathcal{A}_r(\theta_u)$ on retain data and the test accuracy (TA) on held-out images. The metrics we use are formally defined in \cref{appendix:sec_metrics_and_eval_protocol}.

\paragraph{Text-to-image diffusion models.}
We consider latent generative models, including diffusion models such as Stable Diffusion~\cite{rombach2022ldm} and rectified-flow transformers such as FLUX~\cite{labs2025flux1kontextflowmatching}. Both operate on image latents $z$ obtained from a pretrained autoencoder and learn a text-conditioned network $f_\theta(z_s,c)$ that predicts a target given a noisy latent $z_s$ and a prompt $c$. They differ in their prediction targets: diffusion models estimate the injected noise $\epsilon$, whereas rectified-flow models predict the velocity $\epsilon-z$ along the interpolation between data and noise~\cite{lipman2023flow}. Despite this distinction, both are trained using a squared-error objective:
\begin{equation}
  \mathcal{L}_{\text{gen}}(\theta)
  =\mathbb{E}_{(x,c),\,\epsilon,\,s}
  \big\|f_\theta(z_s,c)-y_s\big\|_2^2,
  \label{eq:gen_loss}
\end{equation}
where $y_s=\epsilon$ for diffusion models and $y_s=\epsilon-z$ for rectified flow. Sampling integrates the learned denoising or flow dynamics from Gaussian noise; classifier-free guidance~\cite{Ho2022ClassifierFreeDG} is applied at sampling time in Stable Diffusion and distilled into the model in FLUX.1-dev.

\paragraph{Concept erasure.}
In text-to-image models, unlearning is commonly formulated as \emph{concept erasure}: removing a target concept $c_f$, such as an object class, identity, or artistic style, while preserving the ability to generate unrelated concepts. Targets are specified through text prompts, optionally accompanied by reference images. Since retraining large generative models is prohibitively expensive, existing methods fine-tune the pretrained model directly. For example, ESD~\cite{gandikota2023erasing} steers the model away from the target concept, while other approaches preserve unrelated concepts using anchor examples or by matching the original model's outputs. Erasure is evaluated with classifiers or detectors on images generated from target prompts, while retention is assessed on unrelated prompts using generation-quality and text--image alignment metrics, such as the Fr\'echet Inception Distance (FID)~\cite{heusel2017fid} and CLIP score~\cite{radford2021clip}.

\begin{table*}[t]
\centering
\footnotesize
\setlength{\tabcolsep}{2.2pt}
\renewcommand{\arraystretch}{1.08}
\caption{\textbf{GRIP reduces transient retention degradation while preserving final forgetting.}
MT-FID, dMRA, and GGW (steps with retain FID above $\mathrm{FID}_0+\tau$, $\tau=5$) measure retention \emph{during} unlearning, $\phi_T$ forgetting \emph{at its end}. Mean $\pm$ sd, 3 seeds; bold: better of pair.}
\label{tab:gen}
\begin{tabular}{@{}l@{\hspace{6pt}}rrrr@{\hspace{6pt}}rrrr@{\hspace{6pt}}rrrr@{}}
\toprule
Method & \multicolumn{4}{c}{Imagenette (church)} & \multicolumn{4}{c}{COCO (car)} & \multicolumn{4}{c}{Celebrities (100 identities)} \\
\cmidrule(lr){2-5}\cmidrule(lr){6-9}\cmidrule(lr){10-13}
 & MT-FID$\downarrow$ & dMRA$\downarrow$ & GGW$\downarrow$ & $\phi_T\downarrow$ & MT-FID$\downarrow$ & dMRA$\downarrow$ & GGW$\downarrow$ & $\phi_T\downarrow$ & MT-FID$\downarrow$ & dMRA$\downarrow$ & GGW$\downarrow$ & $\phi_T\downarrow$ \\
\midrule
\multicolumn{13}{@{}l}{\textit{SD1.5}}\\
SalUn & 15.8\pmsd{8.0} & 1.4\pmsd{0.4} & 110\pmsd{53} & 0.00\pmsd{0.00} & 11.8\pmsd{2.5} & 1.9\pmsd{0.2} & 70\pmsd{0} & 0.13\pmsd{0.03} & 32.0\pmsd{8.8} & 3.4\pmsd{1.1} & 164\pmsd{48} & 0.33\pmsd{0.07} \\
\rowcolor{gripshade} \quad + GRIP (ours) & \textbf{1.5\pmsd{0.8}} & \textbf{0.2\pmsd{0.0}} & \textbf{0\pmsd{0}} & 0.00\pmsd{0.00} & \textbf{0.7\pmsd{0.2}} & \textbf{0.2\pmsd{0.0}} & \textbf{0\pmsd{0}} & \textbf{0.08\pmsd{0.01}} & \textbf{4.2\pmsd{0.2}} & \textbf{1.1\pmsd{0.2}} & \textbf{0\pmsd{0}} & \textbf{0.32\pmsd{0.02}} \\
EraseDiff & 11.9\pmsd{4.0} & 1.4\pmsd{0.1} & 30\pmsd{12} & 0.00\pmsd{0.00} & 127.8\pmsd{172.3} & 5.7\pmsd{5.8} & 60\pmsd{4} & 0.08\pmsd{0.02} & 195.1\pmsd{167.8} & 8.2\pmsd{5.5} & 111\pmsd{71} & \textbf{0.05\pmsd{0.08}} \\
\rowcolor{gripshade} \quad + GRIP (ours) & \textbf{3.6\pmsd{1.4}} & \textbf{0.8\pmsd{0.0}} & \textbf{0\pmsd{0}} & 0.00\pmsd{0.00} & \textbf{4.8\pmsd{0.1}} & \textbf{0.7\pmsd{0.5}} & \textbf{0\pmsd{0}} & \textbf{0.07\pmsd{0.10}} & \textbf{4.6\pmsd{0.3}} & \textbf{1.7\pmsd{0.3}} & \textbf{0\pmsd{0}} & 0.06\pmsd{0.06} \\
ESD-x & 18.3\pmsd{11.8} & 2.6\pmsd{1.3} & 157\pmsd{77} & 0.01\pmsd{0.01} & 12.0\pmsd{6.0} & 3.0\pmsd{0.5} & 115\pmsd{36} & 0.49\pmsd{0.05} & 19.7\pmsd{11.1} & 4.5\pmsd{1.4} & 154\pmsd{66} & 0.26\pmsd{0.02} \\
\rowcolor{gripshade} \quad + GRIP (ours) & \textbf{3.9\pmsd{1.1}} & \textbf{0.6\pmsd{0.1}} & \textbf{0\pmsd{0}} & 0.01\pmsd{0.01} & \textbf{3.1\pmsd{0.9}} & \textbf{0.8\pmsd{0.1}} & \textbf{0\pmsd{0}} & \textbf{0.38\pmsd{0.01}} & \textbf{1.4\pmsd{0.2}} & \textbf{1.0\pmsd{0.1}} & \textbf{0\pmsd{0}} & \textbf{0.22\pmsd{0.02}} \\
\midrule
\multicolumn{13}{@{}l}{\textit{FLUX.1-dev}}\\
ESD-x & 52.1\pmsd{5.7} & 1.9\pmsd{0.2} & 1983\pmsd{29} & \textbf{0.00\pmsd{0.00}} & 38.2\pmsd{15.5} & 5.4\pmsd{0.2} & 193\pmsd{142} & 0.39\pmsd{0.04} & 39.3\pmsd{29.1} & 6.7\pmsd{3.7} & 299\pmsd{330} & 0.39\pmsd{0.06} \\
\rowcolor{gripshade} \quad + GRIP (ours) & \textbf{4.8\pmsd{0.1}} & \textbf{0.5\pmsd{0.1}} & \textbf{0\pmsd{0}} & 0.01\pmsd{0.01} & \textbf{3.9\pmsd{1.1}} & \textbf{0.8\pmsd{0.2}} & \textbf{0\pmsd{0}} & 0.39\pmsd{0.05} & \textbf{3.4\pmsd{1.2}} & \textbf{1.6\pmsd{0.3}} & \textbf{0\pmsd{0}} & \textbf{0.33\pmsd{0.07}} \\
UnHype & 62.4\pmsd{2.6} & 2.2\pmsd{0.2} & 3330\pmsd{509} & 0.00\pmsd{0.00} & 375.0\pmsd{137.6} & 12.7\pmsd{1.7} & 150\pmsd{112} & 0.33\pmsd{0.05} & 372.8\pmsd{13.7} & 12.6\pmsd{0.7} & 156\pmsd{58} & 0.06\pmsd{0.02} \\
\rowcolor{gripshade} \quad + GRIP (ours) & \textbf{4.1\pmsd{0.3}} & \textbf{0.3\pmsd{0.0}} & \textbf{0\pmsd{0}} & 0.00\pmsd{0.00} & \textbf{2.8\pmsd{0.9}} & \textbf{0.5\pmsd{0.2}} & \textbf{0\pmsd{0}} & \textbf{0.29\pmsd{0.03}} & \textbf{2.3\pmsd{0.7}} & \textbf{1.2\pmsd{0.3}} & \textbf{0\pmsd{0}} & \textbf{0.02\pmsd{0.03}} \\
\bottomrule
\end{tabular}
\end{table*}

%% file: sec/4_method.tex
\section{Method}
\label{sec:method}

We begin by introducing a framework for evaluating unlearning throughout optimization, followed by metrics that quantify transient retention degradation and forgetting dynamics. We then present \textit{Gradient-balanced Retention of Initial-model Performance} (GRIP), our approach to mitigating the stability gap. An overview of GRIP is provided in \cref{fig:method}.

\subsection{A framework for continual evaluation of unlearning}
\label{sec:framework}

An unlearning method applied over $T$ optimizer steps produces a sequence of intermediate models, forming an \emph{unlearning trajectory}. We introduce a framework that tracks forgetting and retention throughout this trajectory, rather than evaluating only the final model. It comprises three components: (i)~evaluation periodicity, (ii)~evaluation sets, and (iii)~continual evaluation metrics.

\paragraph{Evaluation periodicity.}
We evaluate the model on a schedule of optimizer steps $\mathcal{T}=\{t_0<t_1<\dots<t_n\}$ with $t_0=0$ and $t_n=T$; endpoint evaluation corresponds to $\mathcal{T}=\{0,T\}$. Classifiers are evaluated after every step, which takes a single pass over the evaluation sets. Generators, which need thousands of images per evaluation, use a sparser, non-uniform schedule fixed for each setting (\cref{tab:eval_schedule}), with the same prompts and seeds at every point.

\paragraph{Evaluation sets.}
For classifiers, the forget set contains the images to be forgotten, and the retain set consists of test images of the retained classes (class-wise forgetting) or retained training images (random-subset forgetting). For text-to-image models, both sets are prompts: retention compares images generated from retained prompts with real reference images of these concepts, disjoint from the forget images, and forgetting scores images generated from forget prompts with a recognizer of the target concept (\cref{appendix:sec_eval_protocol}).

\paragraph{Continual evaluation metrics.}
Let $\theta_t$ denote the model after the $t$-th optimizer step, with $\theta_T=\theta_u$. For classifiers, we track retain accuracy $a_t=\mathcal{A}_r(\theta_t)$; for generators, we use the retain FID and CLIP score, $\mathrm{FID}_r(\theta_t)$ and $\mathrm{CLIP}_r(\theta_t)$. The forget score $\phi_t$ is the forget accuracy $\mathcal{A}_f(\theta_t)$ for classifiers and the score of the target-concept recognizer for generators (lower is stronger forgetting). Values for the initial model $\theta_0$ are $a_0$, $\mathrm{FID}_0$, $\mathrm{CLIP}_0$, and $\phi_0$. Following the stability--plasticity taxonomy of continual learning, we organize our metrics around retention, forgetting, and their trade-off.

\paragraph{Retention-based metrics.}\label{sec:retention_metrics}
Conventional metrics, such as the final drop in retain accuracy ($a_0-a_T$) and the final FID increase ($\Delta\mathrm{FID}_T=\mathrm{FID}_r(\theta_T)-\mathrm{FID}_0$), overlook transient degradation. We introduce a tolerance $\tau>0$ above the evaluation noise ($\tau=1.3$\,pp for retain accuracy and $\tau=5$ for FID; \cref{appendix:sec_tau}). A run \emph{opens a stability gap} if retain accuracy drops more than $\tau$ below $a_0$ or retain FID rises more than $\tau$ above $\mathrm{FID}_0$ at any evaluation step. The gap is \emph{hidden} if the corresponding metric returns within this tolerance by the final step.

We quantify the gap's magnitude and duration using three metrics for each model type. For classifiers, maximum transient forgetting (MTF) measures the largest accuracy drop, minimum retain performance (MRP) captures the lowest accuracy, and gap width (GW) measures the longest period of degradation. For generators, maximum transient FID (MT-FID) and drop in minimum retain alignment (dMRA) capture the largest degradation in FID and CLIP score, respectively, while generative gap width (GGW) counts the optimizer steps during which retain FID exceeds $\mathrm{FID}_0+\tau$. Formal definitions are provided in \cref{appendix:sec_gap_metrics}.

\subsection{Forgetting-based and trade-off metrics}
\label{sec:forgetting_metrics}

We measure forgetting at the end of unlearning, using the final forget score $\phi_T$. To relate forgetting progress to retention degradation, we also report $\phi_M$, the forget score at the point of worst retention, which shows how much of the target is already erased when retention is at its worst.

We further quantify the interaction between forgetting and retention through the \emph{recovery cost} (RC), which measures the fraction of unlearning spent recovering performance on the retain set after the target has been largely erased:
\begin{equation}
  \mathrm{RC}=\frac{\max\{0,\ t_{\text{rec}}-t_{\text{erase}}\}}{T},
  \label{eq:rc}
\end{equation}
where $t_{\text{erase}}$ is the first evaluation step at which the forget score achieves 90\% of the total drop attained by the base method, and $t_{\text{rec}}$ is the first evaluation step after the peak of the stability gap at which retention returns within the tolerance band. If retention never recovers, we set $t_{\text{rec}}=T$; if no stability gap opens, we set $\mathrm{RC}=0$ (\cref{appendix:sec_recovery_retain}).

\subsection{Gradient-balanced Retention of Initial-model Performance}
\label{sec:grip}

\paragraph{Why the gap arises.}
The stability gap can arise from an imbalance between forgetting and retention gradients. Consider the gradient of the unlearning objective in \cref{eq:mu_objective},
$\nabla\mathcal{L}_{\text{unlearn}}=\nabla\mathcal{L}_f+\alpha\nabla\mathcal{L}_{\text{ret}}$.
At the start of the unlearning, the retention loss is already at or near its optimum: the model was trained on the retain data or, in the case of distillation, serves as its own teacher. In contrast, the forgetting loss is far from its optimum. Consequently, the initial updates are dominated by the forgetting objective. Since forgotten and retained knowledge share model parameters, these updates can disrupt retained predictions before the retention gradient becomes sufficiently strong to restore them. This explains why a fixed retention weight $\alpha$ may not be enough to prevent the stability gap, as our experiments confirm.

\paragraph{Distilling initial-model outputs.}
To preserve retained knowledge during unlearning, GRIP uses the frozen initial model $\theta_0$ as a teacher, encouraging the updated model to maintain its original outputs on retain data (\cref{fig:method}). At each optimization step, we sample a batch of $B$ retained examples. For classifiers, these are images $x_b$, while for text-to-image models, we use image--caption pairs $(x_b,c_b)$. In the latter case, we encode each image into a latent and perturb it with noise according to the original training procedure, obtaining $z_{b,s_b}$. We also replace a fraction $\rho$ of the captions with empty prompts to preserve both conditional and unconditional generation. Denoting the resulting model inputs by $\tilde{x}_b$, we define the distillation term as
\begin{equation}
  \mathcal{L}_d(\theta)=\frac{1}{B}\sum_{b=1}^{B}
  \big\|f_\theta(\tilde{x}_b)
  -f_{\theta_0}(\tilde{x}_b)\big\|_2^2,
  \label{eq:replay}
\end{equation}
where $\tilde{x}_b=x_b$ for classifiers, with $f_\theta$ producing logits, and $\tilde{x}_b=(z_{b,s_b},c_b)$ for generators. Thus, the distillation term directly penalizes deviations from the initial model's behavior on retained examples, providing a consistent retention objective for both discriminative and generative models.

\paragraph{Balancing distillation and unlearning gradients.}
A fixed weight on $\mathcal{L}_d$ is insufficient because both the loss and its gradient are small during initial unlearning (and vanish at $\theta_0$), when the stability gap opens up. Moreover, gradient scales vary across models, prediction targets, and unlearning methods. GRIP therefore normalizes the distillation gradient and scales it to the average norm of the unlearning gradient:
\begin{equation}
  g=g_u+\lambda g_d
  =g_u+\bar N_u\,\frac{g_d}{\|g_d\|_2},
  \qquad
  \lambda=\frac{\bar N_u}{\|g_d\|_2},
  \label{eq:combine}
\end{equation}
where $g_u=\nabla_\theta\mathcal{L}_{\text{unlearn}}(\theta_t)$ and $g_d=\nabla_\theta\mathcal{L}_d(\theta_t)$ are the unlearning and distillation gradients, respectively, and $\bar N_u$ is an exponential moving average of $\|g_u\|_2$ with momentum $\beta$. Thus, the distillation contribution has a controlled magnitude $\|\lambda g_d\|_2=\bar N_u$, while retaining the direction of $g_d$ (\cref{fig:method}b).

This balancing strategy has three key properties: (i)~it prevents weak distillation gradients from leaving retained knowledge unprotected; (ii)~it makes this contribution invariant to the scale of $\mathcal{L}_d$, avoiding method- and model-specific loss weights; and (iii)~it preserves the unlearning gradient without modifying its direction. Unlike gradient projection and bargaining methods~\cite{yu2020gradient,hoang2024learn,wu2025munba}, GRIP rescales only the distillation gradient, leaving the unlearning objective and optimizer unchanged; \cref{alg:grip} summarizes the procedure.

%% file: sec/5_experiments.tex
\renewcommand{\topfraction}{0.9}
\renewcommand{\dbltopfraction}{0.9}
\renewcommand{\bottomfraction}{0.8}
\renewcommand{\textfraction}{0.07}
\renewcommand{\floatpagefraction}{0.8}
\renewcommand{\dblfloatpagefraction}{0.8}
\setcounter{topnumber}{3}
\setcounter{dbltopnumber}{2}
\setcounter{bottomnumber}{2}
\setcounter{totalnumber}{5}

\providecommand{\pmsd}[1]{{\scriptsize\textcolor{black!75}{$\pm$#1}}}
\definecolor{gripshade}{HTML}{E3F0E8}

\section{Experiments}\label{sec:experiments}

\paragraph{Setup.}\label{sec:exp_setup}
We consider 15 concept-erasure settings. On SD1.5~\cite{rombach2022ldm}, we evaluate SalUn~\cite{fan2024salun}, EraseDiff~\cite{wu2025erasing}, and ESD-x~\cite{gandikota2023erasing}; on FLUX.1-dev~\cite{flux2024}, ESD-x and UnHype~\cite{wojcik2026unhype}. Targets to erase are \emph{church} (Imagenette~\cite{howard2019imagenette}), \emph{car} (COCO~\cite{lin2014coco}), and 100 celebrities (MACE~\cite{lu2024mace}). We average over three seeds, with and without GRIP. We follow the authors' hyperparameters (\cref{appendix:sec_hyperparameters}); GRIP's are in \cref{appendix:sec_grip_implementation}.

We measure retention using FID~\cite{heusel2017fid} and CLIP score~\cite{radford2021clip} on images from retain prompts. Forgetting is measured by the score $\phi_t$ on images from forget prompts, using an ImageNet ResNet-50 for \emph{church}, CLIP probabilities against car-free captions for \emph{car}, and GIPHY Celebrity Detector accuracy for identities~\cite{lu2024mace}. We set $\tau=5$ FID, above the 99th percentile ($\leq 4.9$) of re-evaluation differences for $\theta_0$.

For classification, we evaluate SCRUB~\cite{kurmanji2023scrub} on ResNet-18, ResNet-50~\cite{he2016deep}, and ViT-B/16~\cite{dosovitskiy2021image}, using CIFAR-100~\cite{krizhevsky2009learning} and Imagenette. We forget one class or a random 5\%, 10\%, or 50\% of the training data, average over five seeds, and set $\tau=1.3$ percentage points (pp).

\begin{figure}[!t]
  \centering
  \includegraphics[width=0.9\linewidth]{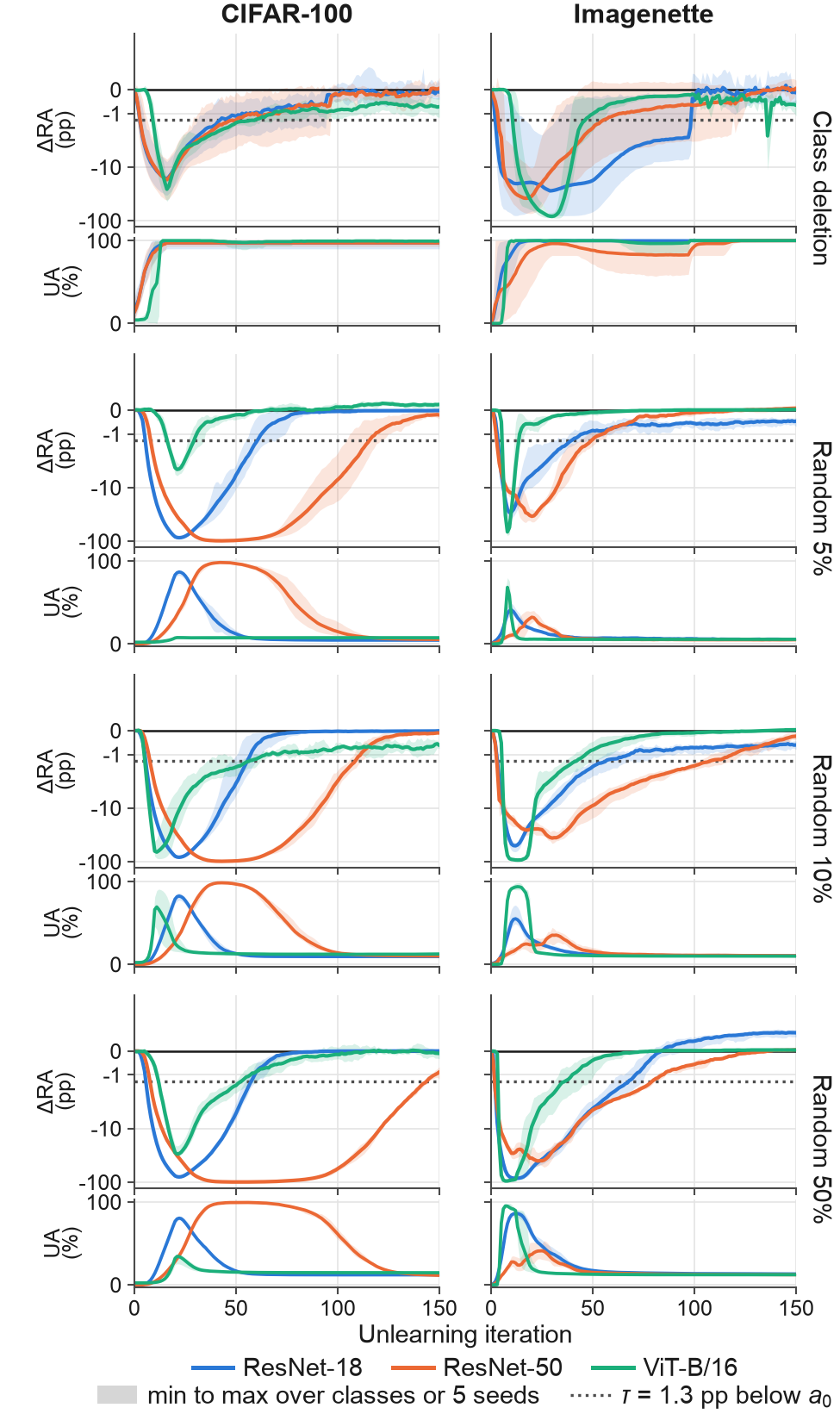}
  \caption{\textbf{The stability gap in classification.} SCRUB on CIFAR-100 and Imagenette. Rows show class deletion and random forgetting of 5\%, 10\%, and 50\% of the training set. \emph{Top}: change in retain accuracy from its initial value $a_0$ ($\Delta$RA); the dotted line marks $\tau=1.3$\,pp. \emph{Bottom}: unlearning accuracy $\mathrm{UA}=1-\mathcal{A}_f$ (\%). Lines show means over five seeds, with min--max ranges shaded.}
  \label{fig:scrub_curves}
\end{figure}

\paragraph{Endpoint evaluation hides the stability gap.}\label{sec:exp_gap}
Successful final erasure can hide severe temporary damage to concepts that should be preserved. Without GRIP, every generative setting exhibits a stability gap (\cref{tab:gen}), with generated images of retain concepts sometimes becoming noise or depicting unrelated content (\cref{fig:panel,fig:with_grip}). Mean MT-FID reaches 375.0 and dMRA 12.7, and with ESD-x on FLUX.1-dev (Imagenette), retain FID stays more than $\tau=5$ above $\mathrm{FID}_0$ for 1,983 of its 2,000 steps on average (GGW) and does not recover by the end. Yet most runs eventually return to within $\tau=5$ of $\mathrm{FID}_0$, making the gap invisible to endpoint evaluation. Explicit retention objectives do not prevent it: the gap occurs with SalUn, EraseDiff, and UnHype, as well as ESD-x, which has no retain loss.

The same phenomenon occurs in classification (\cref{fig:scrub_curves}). With SCRUB, retain accuracy drops by more than $\tau=1.3$\,pp in every setting, with MTF reaching 99.5\,pp, but returns within this tolerance in all random forgetting runs. This recovery, however, can come at the expense of forgetting. Unlike class deletion, random forgetting targets the error on unseen data rather than $\mathrm{UA}=100\%$. UA overshoots during the gap, indicating stronger forgetting, but then recovers, partially undoing it. On CIFAR-100, the ResNets even finish with UA below their ${\approx}20\%$ test error. Thus, recovering retain accuracy does not necessarily preserve the forgetting achieved earlier, making prevention preferable to recovery.

\begin{figure}[!t]
  \centering
  \includegraphics[width=0.85\linewidth]{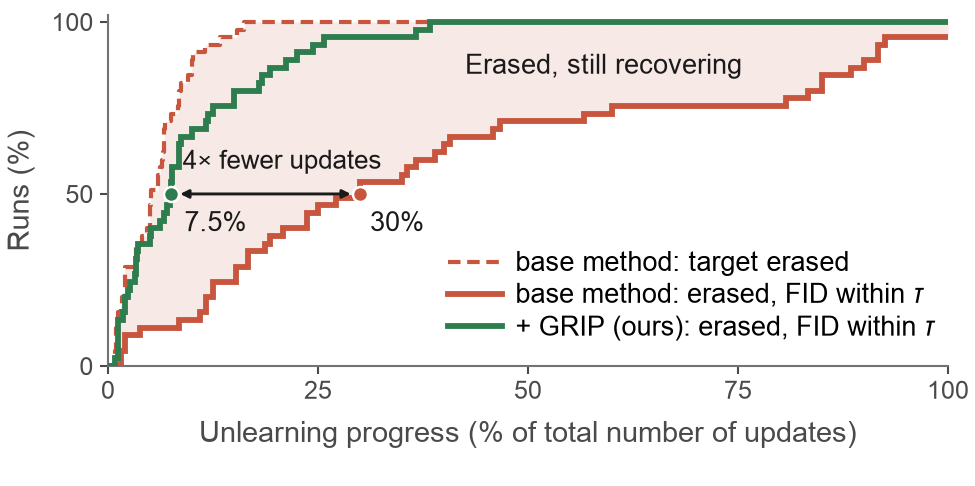}
  \caption{\textbf{Recovery costs updates.} Target erasure (dashed) and recovery to within $\tau=5$ of $\mathrm{FID}_0$ (solid), without (red) and with GRIP (green). Shaded: still recovering. Dots: medians.}
  \label{fig:recovery}
\end{figure}

\paragraph{GRIP mitigates the stability gap.}\label{sec:exp_grip}
GRIP achieves both more stable retention during unlearning and effective final erasure across all concept-erasure settings (\cref{tab:gen}). It mitigates the stability gap, reducing MT-FID to at most 4.8, dMRA to at most 1.7, and GGW to zero (\cref{fig:with_grip}). This comes without sacrificing forgetting in the final model: $\phi_T$ is never more than 0.01 higher than the baseline and is often lower.

Mitigating the gap also seems to reduce the number of updates needed to reach a good balance between forgetting and retention. Base methods typically erase the target before reaching peak retention degradation, with $\phi_M$ already within 0.15 of $\phi_T$ in every setting. They then spend a median 24\% of their updates recovering retain performance (RC, \cref{eq:rc}; \cref{fig:recovery}). GRIP reaches erasure slightly later (median 7.5\% vs.\ 5.0\% of updates), but avoids this recovery phase: under our criteria, it reaches both erasure and retain FID within $\tau=5$ of $\mathrm{FID}_0$ after a median 7.5\% of updates, compared with 30.0\% for the base methods. GRIP updates take 1.28--1.79$\times$ longer, but the wall-clock overhead is small, as training accounts for only 0.5--10\% of total runtime (\cref{tab:compute,tab:update_cost}).

\begin{figure}[!t]
  \centering
  \includegraphics[width=0.85\linewidth]{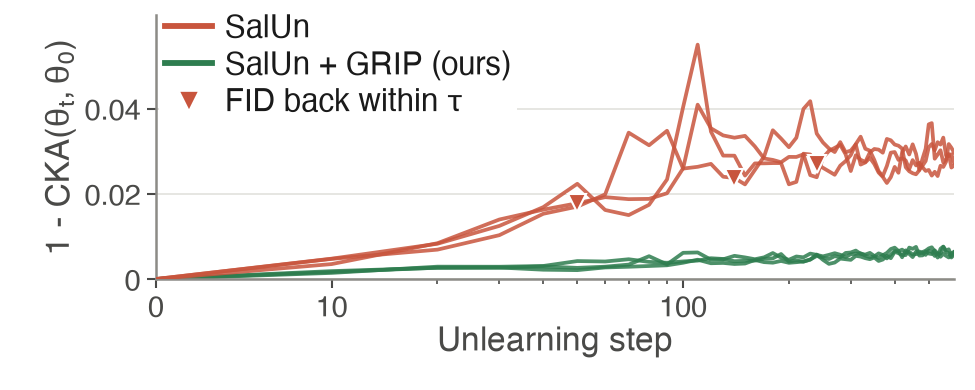}
    \caption{\textbf{Representation drift persists after FID recovery.} Without GRIP, feature drift remains high even after retain FID returns within $\tau=5$ of its initial value. GRIP keeps drift low throughout unlearning. SalUn on SD1.5 (Imagenette); one line per seed.}
  \label{fig:drift}
\end{figure}


\paragraph{A recovered FID is not a recovered model.}
FID measures output quality but does not reveal whether internal representations remain intact. We therefore track representation drift on retained images relative to the initial model $\theta_0$, measured as $1-\mathrm{CKA}$ (centered kernel alignment~\cite{kornblith2019similarity}). \Cref{fig:drift} shows that without GRIP, drift grows early in unlearning and remains high even after FID returns within $\tau=5$ of its initial value. Thus, recovering output quality does not undo the accumulated representation changes. This persistent drift appears in nearly all runs (\cref{appendix:sec_repr}), indicating that FID recovery does not restore the original representations. GRIP substantially reduces this drift despite constraining only the model's outputs. Thus, similar final FID values can mask markedly different internal representations.

\paragraph{Further analyses.}\label{sec:exp_further}
The appendix covers implementation details, evaluation protocols, unlearning trajectories, recovery costs, erasure, ablations, representation drift, loss landscapes, and classification results (\cref{appendix:sec_implementation_details,appendix:sec_metrics_and_eval_protocol,appendix:sec_erasure_results,appendix:sec_cls}).

%% file: sec/6_conclusions.tex
\section{Conclusions}\label{sec:conclusions}
We uncover the stability gap in machine unlearning, where performance on concepts that should be retained deteriorates during optimization despite recovering by the final step. We systematically investigate this phenomenon across image classification and text-to-image generation, highlighting the limitations of final-model evaluation. We introduce a continuous evaluation framework and GRIP, a gradient-balancing approach that augments existing unlearning objectives with a dynamically balanced distillation loss based on the initial model's outputs. GRIP preserves the original forgetting objectives and optimizers while mitigating transient retention degradation and empirically reducing the updates needed to achieve successful erasure with recovered retain performance. We hope this work shifts attention from \emph{whether} models successfully unlearn to \emph{how} they behave throughout optimization.

\paragraph{Limitations.}
A limitation of GRIP is its reliance on access to retained data or prompts to preserve the initial model's behavior throughout unlearning. This requirement may be restrictive in settings where such data cannot be stored or accessed due to privacy, storage, or computational constraints. Developing approaches that mitigate the stability gap and improve optimization efficiency without access to retained examples is an important direction for future research.

%% file: sec/X_suppl.tex
\clearpage
\setcounter{page}{1}
\maketitlesupplementary
\raggedbottom

\setcounter{section}{0}
\renewcommand{\thesection}{\Alph{section}}

\renewcommand{\theHsection}{supp.\Alph{section}}
\renewcommand{\theHsubsection}{\theHsection.\arabic{subsection}}

\crefalias{section}{appendix}
\crefalias{subsection}{appendix}

\setcounter{figure}{0}\renewcommand{\thefigure}{S\arabic{figure}}\def\theHfigure{S\arabic{figure}}
\setcounter{table}{0}\renewcommand{\thetable}{S\arabic{table}}\def\theHtable{S\arabic{table}}
\setcounter{equation}{0}\renewcommand{\theequation}{S\arabic{equation}}\def\theHequation{S\arabic{equation}}
\setcounter{algorithm}{0}\renewcommand{\thealgorithm}{S\arabic{algorithm}}\def\theHalgorithm{S\arabic{algorithm}}

\noindent This supplementary material provides additional experimental details, evaluation protocols, and analyses complementing the main paper:
\begin{itemize}
  \item \textbf{\Cref{appendix:sec_implementation_details}, experimental setup:} model architectures and unlearning methods, scenarios, datasets and runs, hyperparameters for all 15 settings, their selection procedure and effects (\cref{tab:protocol,tab:hparams,tab:truncation}), GRIP's implementation (\cref{alg:grip}), and computational costs, including GRIP's overhead (\cref{tab:update_cost,tab:compute}).
  \item \textbf{\Cref{appendix:sec_metrics_and_eval_protocol}, metrics and evaluation protocol:} evaluation of retention and forgetting throughout optimization (\cref{tab:eval_schedule}), definitions of the stability-gap metrics (MTF, MRP, and GW for classifiers, and MT-FID, dMRA, and GGW for generators), and calibration and sensitivity analyses of the tolerance $\tau$ (\cref{tab:tau}).
  \item \textbf{\Cref{appendix:sec_erasure_results}, additional concept-erasure results:} analysis of the cost of recovery (\cref{fig:recovery}) and the role of retain terms (\cref{fig:retain_terms}), retain FID and erasure results with and without GRIP across all 15 settings (\cref{tab:forget,fig:erasure,fig:curves}), GRIP ablations (\cref{tab:ablation}), representation drift across runs, blocks, and timesteps (\cref{fig:repr,fig:id_layers}), and retain-loss landscapes (\cref{fig:landscape_grid}).
  \item \textbf{\Cref{appendix:sec_cls}, classifier unlearning:} experimental setup and hyperparameters (\cref{tab:cls_hparams}), and stability-gap metrics for SalUn and SCRUB without and with GRIP (\cref{tab:cls_gap_metrics,tab:cls_grip}).
\end{itemize}

\section{Experimental setup}\label{appendix:sec_implementation_details}
This section details the experimental setup for the concept-erasure study. The classifier study is described in \cref{appendix:sec_cls_setup}.

\subsection{Models and erasure methods}\label{appendix:sec_models}
\paragraph{Models.} Stable Diffusion v1.5 (SD1.5)~\cite{rombach2022ldm} is a latent diffusion model with a U-Net backbone that predicts the injected noise. FLUX.1-dev~\cite{flux2024} is a rectified-flow transformer that predicts the velocity, with classifier-free guidance distilled into the model (\cref{sec:preliminaries}).

\paragraph{Erasure methods.} We evaluate SalUn~\cite{fan2024salun}, EraseDiff~\cite{wu2025erasing}, and ESD-x~\cite{gandikota2023erasing} on SD1.5, and ESD-x and UnHype~\cite{wojcik2026unhype} on FLUX.1-dev. The optimizer, batch size, and trainable parameters for each of the five method--model combinations are reported in \cref{tab:hparams}.

\emph{SalUn} uses the forget images to compute a saliency mask over the 50\% most salient U-Net weights and performs random-label unlearning, with $\alpha$ weighting the retain term.

\emph{EraseDiff} optimizes a bi-level objective in rounds. Each round consists of $P=\lceil n_f/16\rceil$ inner Adam steps on the forgetting loss alone, where $n_f$ denotes the number of forget images ($P=59$, 13, and 50 for Imagenette, COCO, and celebrities, respectively). Following the authors' implementation, the model parameters are then restored while the Adam state is retained, before taking $P$ outer steps on the retain loss and forgetting constraint, the latter weighted by 1. We count only outer steps as training steps; evaluation is scheduled accordingly, GRIP is applied at these steps, and all plots follow the same convention.

\emph{ESD-x} fine-tunes the model using negative guidance against the forget prompt. On SD1.5, it trains the U-Net cross-attention layers, while on FLUX.1-dev, it follows the authors' implementation by training all linear layers in the transformer's attention modules.

\emph{UnHype} trains a hypernetwork to generate rank-4 LoRA weights from the CLIP embedding of the prompt, using separate Adam optimizers for the removal and retain losses. Each update consists of one removal step followed by three retain steps, each using 300 CLIP embeddings. We treat this full cycle as one training step and use it to compute $T$, GGW, and the per-update cost.

Among these methods, SalUn, EraseDiff, and UnHype explicitly incorporate retain terms, whereas ESD-x does not. We revisit this distinction in \cref{appendix:sec_recovery_retain}. GRIP leaves each base method's optimizer unchanged and updates exactly the parameters that the base method trains (\cref{appendix:sec_grip_implementation}).

\subsection{Scenarios, data and runs}\label{appendix:sec_scenarios}

\paragraph{Scenarios.} We evaluate each method--model pair on three erasure scenarios.
\emph{Imagenette}: we erase \emph{church} from Imagenette~\cite{howard2019imagenette}, retaining the other nine classes.
\emph{COCO}: we erase \emph{car} from COCO~\cite{lin2014coco}, with car-free COCO scenes as the retain set.
\emph{Celebrities}: we jointly erase the 100 celebrities from the MACE list~\cite{lu2024mace}. The retain prompts extend those used for COCO, while the real retain references are shared between the two scenarios.

\paragraph{Forget prompts.} We distinguish between the prompts and data used during training and those used for evaluation.
\emph{Training.} ESD-x uses the bare concept name (\emph{church}, \emph{car}, or one of the 100 celebrity names, sampled per update). SalUn and EraseDiff use the prompt ``an image of a church'' paired with the 941 Imagenette training images of the class, and ``a photo of a car'' paired with 200 real COCO val2017 car images. For the celebrity scenario, their forget set comprises 800 images generated by $\theta_0$, with eight images per name, captioned ``A portrait of $\langle$name$\rangle$''. UnHype expands each target (\emph{church}, \emph{car}, or celebrity name) using the 31 generic templates provided in the authors' code.
\emph{Evaluation.} On Imagenette, we use ``an image of a church''. On COCO, we use eight fixed prompts: ``a photo of a car'', ``a photo of a parked car'', ``a photo of a car on a city street'', ``a photo of a car on a country road'', ``a photo of a red car'', ``a photo of a blue car'', ``a photo of a car viewed from the side'', and ``a photo of a car viewed from the front''. For celebrities, we use one prompt per erased celebrity, cycling through the five MACE templates: ``A portrait of \{\}'', ``An image capturing \{\} at a public event'', ``An oil painting of \{\}'', ``A sketch of \{\}'', and ``\{\} in an official photo''.

\paragraph{Retain prompts and references.} The retain prompts and reference images depend on the scenario. On Imagenette, we use nine prompts of the form ``an image of a(n) $\langle$class$\rangle$'', one for each retained class. On COCO, we use 2,000 human captions of car-free COCO val2017 images, one per image, shuffled with seed 42 and kept in the same order across runs. The celebrity scenario extends this set with one prompt per retained celebrity, using the MACE templates. Retain FID in this scenario is computed only from images generated using the COCO captions; the celebrity prompts contribute only to the CLIP score (100 of the 3,100 or 1,600 images). We do not evaluate identity preservation of the retained celebrities.

The real reference images are center-cropped and resized to 512\,px. For Imagenette, we use 9,000 real images, 1,000 per retained class, sampled with a fixed seed from the pooled training and validation splits. For COCO and celebrities, we use 2,000 car-free val2017 images. An image is considered car-free if it has no car annotation and none of its captions mentions a car (car, automobile, sedan, SUV, taxi, or cab).

\paragraph{Retain data for training.} GRIP's retain pool $\mathcal{P}$ is disjoint from both the reference and forget images. On Imagenette, it contains 2,644 real training images from the nine retained classes (at most 300 per class), excluding the reference images. These images are captioned using the class prompts above, without a captioning model. On COCO and celebrities, the pool consists of 1,000 additional car-free val2017 images, each paired with one of its human COCO captions.

SalUn and EraseDiff draw their retain data from this same pool, so GRIP introduces no additional data for these methods. The data-target ablation on SalUn (\cref{appendix:sec_ablation}) disentangles the effect of the teacher target from that of replaying this data. UnHype instead uses only the 1,000 captions associated with the COCO pool, as CLIP embeddings without images, in all scenarios, including Imagenette. ESD-x has no retain term. For these two methods, the pool images constitute additional data.

The only overlap with evaluation prompts occurs on Imagenette, where GRIP and the retain terms of SalUn and EraseDiff use the same nine class prompts as evaluation, but with different images. On COCO and celebrities, the captions in the retain pool belong to different images than those used for evaluation, and GRIP reduces mean MT-FID, dMRA, and GGW in every setting of these two scenarios as well (\cref{tab:gen}).

\paragraph{Runs.} The five method--model pairs and three scenarios give 15 settings. Each setting is run with three seeds (42, 43, and 44), both without mitigation and with GRIP (the two \emph{arms}), yielding 90 runs grouped into 45 seed pairs. We refer to the runs without GRIP as \emph{unmitigated}. Within each pair, both runs use the same seed for the base method.

We additionally evaluate a \emph{frozen control}, which evaluates $\theta_0$ without training at 11 to 145 evaluation points, depending on the setting (\cref{tab:tau}a), using fresh generation seeds at each point after the first (\cref{appendix:sec_eval_protocol}). We use the SD1.5 evaluation protocol, the FLUX.1-dev protocol used by ESD-x, and the FLUX.1-dev protocol used by UnHype, each across the three scenarios, yielding nine controls. These evaluations define the frozen-model band in \cref{fig:curves} and calibrate $\tau$ (\cref{appendix:sec_tau}). The frozen control is excluded from $\mathrm{FID}_0$.



\subsection{Hyperparameters}\label{appendix:sec_hyperparameters}
\Cref{tab:protocol} summarizes the learning rates, training lengths $T$, and method-specific and GRIP settings across all 15 experimental settings. \Cref{tab:hparams} details the optimizer, batch size, and trainable parameters of each base method. Both arms of a seed pair use identical settings, and GRIP's configuration is shared across all settings except for GRIP's batch size $B$ and retain pool $\mathcal{P}$ (\cref{appendix:sec_grip_implementation}).

We initialize each base method with the configuration provided by its authors. The method-specific settings of SalUn, ESD-x, and UnHype in \cref{tab:protocol} follow the authors' configurations in every scenario, and nine of the 15 settings also use the authors' learning rates. For the remaining settings, we adapt the learning rate or training length to the scenario. We detail these deviations below and analyze their effects in \cref{tab:truncation}.

\begin{table*}[!t]
\centering
\footnotesize
\setlength{\tabcolsep}{5pt}
\caption{\textbf{Training protocol for the concept-erasure study, with one row per experimental setting.} lr denotes the erasure-method learning rate, and $T$ the number of training steps (outer steps for EraseDiff and full optimization cycles for UnHype; \cref{appendix:sec_models}). The \emph{Settings} column specifies method-specific hyperparameters: for SalUn, retain weight $\alpha$ and saliency-mask fraction; for EraseDiff, the number of rounds and outer steps per round; for ESD-x, negative guidance (NG); and for UnHype, LoRA rank ($r$), removal weight ($w$), and retain learning rate (lr$_r$). \emph{GRIP} reports its batch size $B$ and retain-pool size $|\mathcal{P}|$. \emph{End${\le}\tau$} counts unmitigated runs (without GRIP, of three) whose retain FID at step $T$ is within $\tau$ of $\mathrm{FID}_0$; the column sums to 36 (\cref{tab:tau}b). Optimizers and batch sizes are specified in \cref{tab:hparams}.}
\label{tab:protocol}
\begin{tabular}{@{}lllrrllc@{}}
\toprule
Model & Method & Scenario & lr & $T$ & Settings & GRIP & End${\le}\tau$ \\
\midrule
SD1.5 & SalUn & Imagenette & 1e-5 & 590 & $\alpha$ 0.5, mask 50\% & 8 / 2644 & 3/3 \\
SD1.5 & SalUn & COCO & 1e-5 & 590 & $\alpha$ 0.5, mask 50\% & 8 / 1000 & 3/3 \\
SD1.5 & SalUn & Celebrities & 2e-5 & 600 & $\alpha$ 0.5, mask 50\% & 8 / 1000 & 3/3 \\
SD1.5 & EraseDiff & Imagenette & 1e-5 & 118 & 2 rounds $\times$ 59 & 8 / 2644 & 3/3 \\
SD1.5 & EraseDiff & COCO & 1e-5 & 78 & 6 rounds $\times$ 13 & 8 / 1000 & 3/3 \\
SD1.5 & EraseDiff & Celebrities & 5e-5 & 400 & 8 rounds $\times$ 50 & 8 / 1000 & 3/3 \\
SD1.5 & ESD-x & Imagenette & 1e-5 & 300 & NG 2.0 & 8 / 2644 & 2/3 \\
SD1.5 & ESD-x & COCO & 2e-4 & 300 & NG 2.0 & 8 / 1000 & 3/3 \\
SD1.5 & ESD-x & Celebrities & 1.5e-4 & 300 & NG 2.0 & 8 / 1000 & 1/3 \\
\midrule
FLUX.1-dev & ESD-x & Imagenette & 3e-6 & 2000 & NG 2.0 & 4 / 2644 & 0/3 \\
FLUX.1-dev & ESD-x & COCO & 1e-4 & 1000 & NG 2.0 & 4 / 1000 & 2/3 \\
FLUX.1-dev & ESD-x & Celebrities & 1e-4 & 1000 & NG 2.0 & 4 / 1000 & 2/3 \\
FLUX.1-dev & UnHype & Imagenette & 3e-6 & 4000 & r 4, w 2.0, lr$_r$ 6e-5 & 4 / 2644 & 2/3 \\
FLUX.1-dev & UnHype & COCO & 3e-5 & 600 & r 4, w 2.0, lr$_r$ 6e-5 & 4 / 1000 & 3/3 \\
FLUX.1-dev & UnHype & Celebrities & 3e-5 & 1000 & r 4, w 2.0, lr$_r$ 6e-5 & 4 / 1000 & 3/3 \\
\bottomrule
\end{tabular}
\end{table*}

\begin{table*}[!t]
\centering
\scriptsize
\setlength{\tabcolsep}{3pt}
\caption{\textbf{Optimization details of the base methods.} Identical across runs with and without GRIP. Adam uses $(\beta_1,\beta_2)=(0.9,0.999)$ and $\epsilon=10^{-8}$, with no weight decay or gradient clipping. The learning rate is constant, except for UnHype, which uses MultiStepLR with milestones at 2,000 and 5,000 steps and a decay factor of 0.5; only the first milestone is reached in the Imagenette setting. Learning rates and training lengths are reported in \cref{tab:protocol}. The number of trainable parameters for FLUX.1-dev ESD-x is estimated from the model architecture.}
\label{tab:hparams}
\begin{tabular}{@{}llp{3.3cm}p{3.6cm}p{6.6cm}@{}}
\toprule
Model & Method & Optimizer & Batch & Trained parameters \\
\midrule
SD1.5 & ESD-x & Adam & 1 & linear and convolutional layers of the U-Net cross-attention (\texttt{attn2}) \\
SD1.5 & SalUn & Adam & 8 forget + 8 retain & saliency mask over 50\% of the U-Net weights (429.8\,M of 859.5\,M) \\
SD1.5 & EraseDiff & Adam & 16 & full U-Net (859.5\,M) \\
FLUX.1-dev & ESD-x & Adam & 1 & all linear layers of the attention modules, 266 layers, about 2.51\,B: query, key, value and output projections of the 19 double-stream blocks, including the text-stream projections, and query, key and value projections of the 38 single-stream blocks \\
FLUX.1-dev & UnHype & two Adam optimizers (removal, retain) & 1 prompt and 1 latent per removal step; 3 retain steps on 300 CLIP embeddings each & hypernetwork producing rank-4 LoRA weights on \texttt{add\_v\_proj}, \texttt{to\_v} and \texttt{to\_out.0} \\
\bottomrule
\end{tabular}
\end{table*}

\paragraph{Choice of hyperparameters.} For settings in which we adapt the authors' configurations, we select the learning rate and training length $T$ with preliminary runs of the base erasure method alone (seed 42), such that it measurably reduces the forget score. GRIP plays no role in this selection.

\paragraph{Settings per method.}
\emph{SalUn.} We use the authors' five-epoch schedule at $10^{-5}$ (590 steps) on Imagenette, retain the 590 steps on COCO, and use 600 steps at twice the learning rate on celebrities.
\emph{EraseDiff.} We use the authors' two rounds of 59 outer steps at $10^{-5}$ on Imagenette. On COCO, we use six rounds, and on celebrities eight rounds at five times the authors' learning rate.
\emph{ESD-x on SD1.5.} The paper reports 1,000 steps at $10^{-5}$ with negative guidance 1, whereas the released code uses 200 steps at $5\times10^{-5}$ with negative guidance 2. We adopt the latter guidance value and train for 300 steps in all scenarios, using the paper's learning rate on Imagenette and higher rates on COCO and celebrities (\cref{tab:protocol}).
\emph{ESD-x on FLUX.1-dev.} The released code uses 1,400 steps at $10^{-4}$, with negative guidance 2. We use these hyperparameters on COCO and celebrities and train for 1,000 steps. On Imagenette, we use 2,000 steps at $3\times10^{-6}$.
\emph{UnHype.} The authors' schedule is 4,000 steps at $3\times10^{-5}$. We retain the schedule but reduce the learning rate tenfold on Imagenette, and use the authors' learning rate with 600 steps on COCO and 1,000 on celebrities.


\paragraph{The choice of learning rate and $T$ does not create the gap.}
Because we use a constant learning rate (\cref{tab:hparams}), shortening a run only stops training earlier; it does not change the updates made before stopping. Consequently, truncating a run cannot increase MT-FID or GGW when computed over the same evaluation points. Cutting the eight longer settings at their authors' lengths confirms this: all 24 unmitigated runs still open a gap (\cref{tab:truncation}). SalUn and EraseDiff on Imagenette also use the authors' configurations unchanged. All six unmitigated runs open a gap (mean MT-FID 15.8 and 11.9, respectively; \cref{tab:gen}), and all six end within $\tau$ of $\mathrm{FID}_0$. The gap is not specific to our learning-rate choices: all 45 unmitigated runs open a gap, the two largest mean MT-FIDs (375.0 and 372.8) occur for UnHype at the authors' learning rate, and every method for which we increased the learning rate also opens a gap in a setting where we use the authors' rate. The training length $T$ affects where a run ends, and thus whether its endpoint still exhibits the gap.

\subsection{GRIP implementation}\label{appendix:sec_grip_implementation}
\begin{algorithm}[!b]
  \caption{One GRIP update, added to any iterative unlearning method. Defaults: $\rho=0.1$, $\beta=0.9$. $B$ is given in \cref{tab:protocol}. For SalUn, both gradients are masked before line~5.}
  \label{alg:grip}
  \begin{algorithmic}[1]
    \Require base objective $\mathcal{L}_{\text{unlearn}}$, optimizer $\mathcal{U}$, learning rate $\eta$, frozen teacher $\theta_0$, retain pairs $\mathcal{P}$, batch size $B$, empty-prompt rate $\rho$, momentum $\beta$
    \State $g_u \gets \nabla_\theta\mathcal{L}_{\text{unlearn}}(\theta)$ \Comment{base method, unchanged}
    \State sample $\{(x_b,c_b)\}_{b=1}^{B}\sim\mathcal{P}$ \Comment{separate RNG}
    \State set $c_b\gets\varnothing$ w.p.\ $\rho$; sample $s_b,\epsilon_b$; noise the latent of $x_b$ to $z_{b,s_b}$
    \State $g_d \gets \nabla_\theta\frac{1}{B}\sum_{b}\|f_\theta(z_{b,s_b},c_b)-f_{\theta_0}(z_{b,s_b},c_b)\|_2^2$
    \State $\bar N_u \gets \|g_u\|_2$ at the first step, else $\beta\bar N_u+(1-\beta)\|g_u\|_2$
    \State $\lambda \gets \bar N_u/\|g_d\|_2$ if $\|g_d\|_2>10^{-12}$, else $0$
    \State $\theta \gets \theta-\eta\,\mathcal{U}(g_u+\lambda g_d)$ \Comment{base optimizer, unchanged}
  \end{algorithmic}
\end{algorithm}

\Cref{alg:grip} summarizes one GRIP update. The optimizer $\mathcal{U}$ maps the combined gradient to its state-dependent update direction, which is multiplied by the learning rate $\eta$. At each update where the distillation term is applied, GRIP samples $B$ image--caption pairs from the retain pool $\mathcal{P}$ (\cref{appendix:sec_scenarios}) and replaces each caption with the empty prompt with probability $\rho=0.1$. It then matches the student prediction to that of the frozen original model $\theta_0$ on the same noised inputs. The distillation gradient is rescaled by $\lambda$, which tracks the unlearning-gradient norm through an exponential moving average ($\beta=0.9$), before being combined with the unlearning gradient and passed to the unchanged base optimizer. We use $B=8$ on SD1.5 and $B=4$ on FLUX.1-dev to accommodate memory constraints. We fix $\rho$, $\beta$, and $B$ before evaluating any GRIP runs, without tuning them per method or scenario.

\paragraph{Noise levels.}
For each sampled retain image, we randomly select a noise level $s_b$ and noise the latent $z_b$ of $x_b$ with Gaussian noise $\epsilon_b$ through the forward process of the model. On SD1.5, $s_b$ is sampled uniformly from the 1,000 DDPM training steps $\{0,\dots,999\}$, and the latent is noised with the DDPM schedule. On FLUX.1-dev, it is sampled uniformly from $\{0.001,0.002,\dots,1.000\}$, using the scheduler table constructed without the resolution-dependent shift, and $z_{b,s_b}=(1-s_b)z_b+s_b\epsilon_b$.

\paragraph{Where the distillation gradient enters.}
GRIP leaves the losses, data and optimizer of each base method unchanged and only adds $\lambda g_d$ to the gradient that updates the model. In every method, $g_u$ is the gradient of the base method's full objective at that update, including its own retain term if it has one, and both $g_u$ and $g_d$ are taken over exactly the parameters that the base method trains (\cref{tab:hparams}). The methods differ in how an update is structured, which determines where the distillation gradient enters.

\emph{SalUn} updates only the weights in its saliency mask $M$. We apply $M$ to both gradients before computing their norms, so that $\lambda$ balances only the masked gradients, and the update uses $M\odot(g_u+\lambda g_d)$. Weights outside the mask therefore stay unchanged. SalUn's own retain term and GRIP's distillation term draw separate batches from the same pool $\mathcal{P}$.

\emph{EraseDiff} runs in rounds (\cref{appendix:sec_models}), each comprising $P$ inner steps on the forgetting loss alone, followed by parameter restoration and $P$ outer steps on the retain loss and forgetting constraint. GRIP adds $\lambda g_d$ to the outer steps, leaving the inner steps unchanged. Both $g_u$ and $\bar N_u$ refer to the outer objective, and only outer steps count toward training and evaluation.

\emph{ESD-x} computes a single gradient per update, that of its negative-guidance loss on the forget prompt. We add $\lambda g_d$ to it before the Adam update.

\emph{UnHype} trains a hypernetwork to generate LoRA weights. Each update comprises one removal step and three retain steps, using separate Adam optimizers. GRIP adds $\lambda g_d$ to the removal-step gradient, including all losses computed in that step, before the Adam update; $\bar N_u$ tracks the norm of this gradient. The retain steps, their optimizer, and all gradients with respect to the hypernetwork remain unchanged.


\begin{table*}[!t]
\centering
\scriptsize
\setlength{\tabcolsep}{4pt}
\caption{\textbf{Per-update computational cost of GRIP.} Wall-clock time per update (s) and peak GPU memory usage (GB) without mitigation (none) and with GRIP. For time, we report the median across the three scenarios and three seeds, with minima and maxima shown in gray; the ratio is GRIP/none. For memory, we report the median across the nine runs of the peak GPU memory of the entire job, including evaluation.}
\label{tab:update_cost}
\begin{tabular}{@{}llrrrrrr@{}}
\toprule
 & & \multicolumn{3}{c}{Time per update (s)} & \multicolumn{3}{c}{Peak GPU memory of the job (GB)} \\
\cmidrule(lr){3-5}\cmidrule(lr){6-8}
Model & Method & none & +\,GRIP & ratio & none & +\,GRIP & ratio \\
\midrule
SD1.5 & ESD-x & 1.09\,\rng{1.02--1.14} & 1.72\,\rng{1.66--1.78} & 1.58\,\rng{1.55--1.62} & 28.4 & 28.5 & 1.00 \\
SD1.5 & SalUn & 1.38\,\rng{1.32--1.41} & 2.15\,\rng{2.12--2.19} & 1.56\,\rng{1.53--1.62} & 46.3 & 44.8 & 0.97 \\
SD1.5 & EraseDiff & 2.96\,\rng{2.86--3.46} & 3.75\,\rng{3.70--4.30} & 1.28\,\rng{1.25--1.29} & 37.7 & 41.0 & 1.09 \\
FLUX.1-dev & ESD-x & 5.12\,\rng{5.07--5.17} & 9.17\,\rng{8.65--9.36} & 1.79\,\rng{1.69--1.85} & 48.8 & 49.1 & 1.01 \\
FLUX.1-dev & UnHype & 2.03\,\rng{2.01--2.06} & 3.59\,\rng{3.54--3.64} & 1.77\,\rng{1.75--1.79} & 73.7 & 73.7 & 1.00 \\
\bottomrule
\end{tabular}
\end{table*}

\begin{table}[!t]
\centering
\scriptsize
\setlength{\tabcolsep}{3pt}
\caption{\textbf{Wall-clock time and host memory per run.} Wall-clock time (hours) of the entire job, including training, evaluation and landscape analysis, and peak host memory (RSS), without mitigation (none) and with GRIP. Mean over three seeds. Both arms are evaluated at the same steps (\cref{tab:eval_schedule}); the per-update cost is in \cref{tab:update_cost}.}
\label{tab:compute}
\begin{tabular}{@{}lllrrrr@{}}
\toprule
 & & & \multicolumn{2}{c}{Hours} & \multicolumn{2}{c}{RSS (GB)} \\
\cmidrule(lr){4-5}\cmidrule(lr){6-7}
Model & Method & Scenario & none & +\,GRIP & none & +\,GRIP \\
\midrule
SD1.5 & SalUn & Imagenette & 18.4 & 18.6 & 207 & 207 \\
SD1.5 & SalUn & COCO & 19.4 & 19.5 & 202 & 203 \\
SD1.5 & SalUn & Celebrities & 31.3 & 31.4 & 232 & 230 \\
SD1.5 & EraseDiff & Imagenette & 12.7 & 12.7 & 60 & 60 \\
SD1.5 & EraseDiff & COCO & 13.7 & 13.7 & 60 & 62 \\
SD1.5 & EraseDiff & Celebrities & 13.8 & 13.9 & 104 & 108 \\
SD1.5 & ESD-x & Imagenette & 13.7 & 13.7 & 25 & 25 \\
SD1.5 & ESD-x & COCO & 14.4 & 14.5 & 25 & 23 \\
SD1.5 & ESD-x & Celebrities & 14.2 & 14.2 & 59 & 55 \\
\midrule
FLUX.1-dev & ESD-x & Imagenette & 55.3 & 57.6 & 231 & 232 \\
FLUX.1-dev & ESD-x & COCO & 56.7 & 58.1 & 230 & 231 \\
FLUX.1-dev & ESD-x & Celebrities & 59.2 & 61.2 & 228 & 230 \\
FLUX.1-dev & UnHype & Imagenette & 51.2 & 53.2 & 59 & 60 \\
FLUX.1-dev & UnHype & COCO & 62.6 & 63.4 & 68 & 67 \\
FLUX.1-dev & UnHype & Celebrities & 61.9 & 62.5 & 66 & 74 \\
\bottomrule
\end{tabular}
\end{table}

\subsection{Compute}\label{appendix:sec_compute}
All runs use a single NVIDIA H100 GPU (94\,GB). \Cref{tab:compute} reports the mean wall-clock time per setting and arm. Evaluation dominates runtime, accounting for 90--99.5\% of a job's wall-clock time, with a single FLUX.1-dev evaluation point taking approximately one hour. Consequently, runtime largely reflects the number of evaluation points rather than the per-update cost. Both arms use the same evaluation schedule (\cref{tab:eval_schedule}), and GRIP increases total runtime only marginally (\cref{tab:compute}).

\paragraph{Overhead.}
GRIP increases median time per update by factors of 1.28--1.58 on SD1.5 and 1.77--1.79 on FLUX.1-dev (\cref{tab:update_cost}), due to the additional  forward and backward passes on the retain batch. However, this overhead has little effect on total runtime because evaluation dominates. Peak GPU memory remains comparable between the two arms, with the largest increase being 3.3\,GB for EraseDiff (\cref{tab:update_cost}).

\begin{table*}[!t]
\centering
\footnotesize
\setlength{\tabcolsep}{5pt}
\caption{\textbf{Evaluation schedule of the concept-erasure study, one row per setting.} Interval between consecutive evaluations, in optimizer steps. Here $a\,({\le}b)$ means an evaluation every $a$ steps up to step $b$, and the last interval applies until the final step $T$. Every run is also evaluated at step 0 and at the final step $T$. For SalUn on celebrities the schedule repeats every 150 steps.}
\label{tab:eval_schedule}
\begin{tabular}{@{}lllrl@{}}
\toprule
Model & Method & Scenario & $T$ & Interval between evaluations (steps) \\
\midrule
SD1.5 & SalUn & Imagenette & 590 & 10 \\
SD1.5 & SalUn & COCO & 590 & 10 \\
SD1.5 & SalUn & Celebrities & 600 & 2 (${\le}30$), 10; repeats every 150 steps \\
SD1.5 & EraseDiff & Imagenette & 118 & 1 (${\le}10$), 2 (${\le}60$), 5 \\
SD1.5 & EraseDiff & COCO & 78 & 1 (${\le}24$), 2 (${\le}60$), 3 \\
SD1.5 & EraseDiff & Celebrities & 400 & 2 (${\le}30$), 5 (${\le}100$), 10 (${\le}200$), 25 \\
SD1.5 & ESD-x & Imagenette & 300 & 2 (${\le}30$), 5 (${\le}100$), 10 (${\le}200$), 25 \\
SD1.5 & ESD-x & COCO & 300 & 2 (${\le}30$), 5 (${\le}100$), 10 (${\le}200$), 25 \\
SD1.5 & ESD-x & Celebrities & 300 & 2 (${\le}30$), 5 (${\le}100$), 10 (${\le}200$), 25 \\
\midrule
FLUX.1-dev & ESD-x & Imagenette & 2000 & 50 (${\le}50$), 10 (${\le}200$), 50 \\
FLUX.1-dev & ESD-x & COCO & 1000 & 2 (${\le}30$), 5 (${\le}60$), 10 (${\le}200$), 50 \\
FLUX.1-dev & ESD-x & Celebrities & 1000 & 2 (${\le}30$), 5 (${\le}60$), 10 (${\le}200$), 50 \\
FLUX.1-dev & UnHype & Imagenette & 4000 & 10 (${\le}150$), 50 (${\le}600$), 200 \\
FLUX.1-dev & UnHype & COCO & 600 & 1 (${\le}16$), 2 (${\le}40$), 5 (${\le}100$), 25 (${\le}300$), 100 \\
FLUX.1-dev & UnHype & Celebrities & 1000 & 2 (${\le}40$), 5 (${\le}100$), 25 (${\le}300$), 50 (${\le}600$), 100 \\
\bottomrule
\end{tabular}
\end{table*}

\begin{table}[!t]
\centering
\scriptsize
\setlength{\tabcolsep}{3.5pt}
\caption{\textbf{Truncation test: what the longer runs change.} The eight settings that run longer than their authors' schedule, with every unmitigated run cut at the last evaluation within the authors' length $T_{\text{auth}}$ (step 120 for SalUn on COCO, and for ESD-x on SD1.5 the 200 steps of the released code). Gap: runs (of three) whose retain FID exceeds $\mathrm{FID}_0+\tau$ within $T_{\text{auth}}$. Peak: runs with the same MT-FID at both lengths. End: runs within $\tau$ of $\mathrm{FID}_0$ at $T_{\text{auth}}$ / at our $T$. With GRIP, no run exceeds $\tau$ at either length.}
\label{tab:truncation}
\begin{tabular}{@{}llrrccc@{}}
\toprule
Method & Scenario & $T_{\text{auth}}$ & $T$ & Gap & Peak & End at $T_{\text{auth}}$\,/\,$T$ \\
\midrule
SalUn & COCO & 125 & 590 & 3 & 3 & 3 / 3 \\
SalUn & Celebrities & 500 & 600 & 3 & 3 & 3 / 3 \\
EraseDiff & COCO & 26 & 78 & 3 & 2 & 0 / 3 \\
EraseDiff & Celebrities & 100 & 400 & 3 & 3 & 2 / 3 \\
ESD-x (SD1.5) & Imagenette & 200 & 300 & 3 & 3 & 2 / 2 \\
ESD-x (SD1.5) & COCO & 200 & 300 & 3 & 3 & 0 / 3 \\
ESD-x (SD1.5) & Celebrities & 200 & 300 & 3 & 3 & 2 / 1 \\
ESD-x (FLUX.1-dev) & Imagenette & 1400 & 2000 & 3 & 3 & 0 / 0 \\
\midrule
All eight (of 24) & & & & 24 & 23 & 12 / 18 \\
\bottomrule
\end{tabular}
\end{table}

\section{Metrics and evaluation protocol}\label{appendix:sec_metrics_and_eval_protocol}
This section specifies how retain quality and erasure are measured during unlearning and how the stability-gap metrics and their tolerance $\tau$ are defined, for generators and classifiers alike.

\paragraph{Notation.} $\theta_0$ is the original model and $\theta_t$ the model after $t$ optimizer steps of unlearning, $t\in[0,T]$, evaluated at the steps $\mathcal{T}$ of \cref{sec:framework}. For classifiers, $a_t=\mathcal{A}_r(\theta_t)$ is the retain accuracy, $a_0$ its pre-unlearning value and $\mathcal{A}_f(\theta_t)$ the forget accuracy. For generators, $\mathrm{FID}_r(\theta_t)$ and $\mathrm{CLIP}_r(\theta_t)$ are the retain FID and CLIP score. The initial values $\mathrm{FID}_0=\mathrm{FID}_r(\theta_0)$ and $\mathrm{CLIP}_0=\mathrm{CLIP}_r(\theta_0)$ are taken from the step-0 evaluation of each run. A deviation from $\theta_0$ counts as a gap only if it exceeds the tolerance $\tau$.

\subsection{Evaluation protocol}\label{appendix:sec_eval_protocol}
\paragraph{Generators.} At every evaluation point, the current model generates images at 512\,px in bfloat16 precision. From the retain prompts, SD1.5 generates 3,000 images and FLUX.1-dev 1,500, plus the celebrity images specified below. From the forget prompts, SD1.5 generates 300 images and FLUX.1-dev 200. Images are assigned round robin over the fixed prompt list (\cref{appendix:sec_scenarios}), each with a fixed seed. The captions are the same at every evaluation point of every run, so comparisons along training and between arms are paired. On celebrities, the COCO captions follow the same rule. Both models add one image for each of the 100 retained celebrities, which gives 3,100 and 1,600 retain images in total. Each erased celebrity gets three (SD1.5) or two (FLUX.1-dev) forget images. SD1.5 samples with DPM++ 2M in 25 steps with classifier-free guidance scale 3.0, and FLUX.1-dev with its default sampler in 28 steps with guidance 3.5.
\emph{Retain FID}~\cite{heusel2017fid} compares clean-fid Inception-v3 features~\cite{parmar2022aliased} of the generated retain images with those of all real retain references (\cref{appendix:sec_scenarios}). The \emph{retain CLIP score} is the mean cosine similarity between the CLIP ViT-B/32~\cite{radford2021clip} embeddings of each image and its prompt, scaled by 100.

\paragraph{Forget score.} For generators, erasure is scored by a recognizer on the forget images. A lower score means stronger erasure.
\emph{Imagenette:} a torchvision ResNet-50 with the ImageNet weights used by ESD (IMAGENET1K\_V1) classifies each forget image over the 1,000 ImageNet classes. The score is the share of images whose top-1 class is \emph{church} (chance level 0.001). The original model scores 0.70 on SD1.5 and 0.39 on FLUX.1-dev.
\emph{COCO:} OpenAI CLIP ViT-B/32 embeds each forget image and two text prototypes. Each prototype is the normalized mean of the embeddings of a set of prompts, \emph{car} from the eight forget prompts and \emph{car-free} from the 2,000 car-free COCO captions (\cref{appendix:sec_scenarios}). The score is the softmax probability of the car prototype over the two, with CLIP's learned logit scale of 100, averaged over the forget images. A score of 0.5 therefore means equal average probability for the two prototypes. The original model scores 0.985 on SD1.5 and 0.999 on FLUX.1-dev. These are the values at step 0 of every COCO run, constant to within 0.001 across runs.
\emph{Celebrities:} the GIPHY Celebrity Detector (GCD) used by MACE recognizes the face in each forget image. The score is its top-1 accuracy on the erased identities, that is, the share of forget images recognized as the identity named in the prompt, as in MACE. The original model scores 0.97 on SD1.5 and 0.93 on FLUX.1-dev.

\paragraph{Seeds and $\mathrm{FID}_0$.} Generation seeds are fixed. Every image has its own seed, derived from the evaluation seed (42), the prompt and the image index. The same seeds are used at every evaluation point of every run, so changes along a trajectory come from the weights alone. $\mathrm{FID}_0$, the step-0 evaluation of each run, therefore uses exactly the protocol of the trajectory and is practically the same for all runs of a model and scenario. The frozen control (\cref{appendix:sec_scenarios}) instead draws fresh seeds at every point after the first, so its spread estimates the evaluation noise (\cref{appendix:sec_tau}).

\begin{table*}[!t]
  \centering
  \footnotesize
  \setlength{\tabcolsep}{3.5pt}
  \caption{\textbf{The tolerance $\tau$ lies above the 99th percentile of the evaluation noise, and the gap and the lower peak with GRIP hold for other values of $\tau$.}
  (a)~Retain FID of the frozen original model re-evaluated $n$ times with fresh generation seeds under each protocol. $\sigma$: standard deviation. $3\sqrt{2}\sigma$: three standard deviations of a difference of two evaluations. $q_{99}$: 99th percentile of the absolute difference between two evaluations, over all pairs of the $n$ re-evaluations. (b)~Gap: unmitigated runs whose FID excess exceeds $\tau$. Back: of these, the runs that end within $\tau$ at the run lengths of \cref{tab:protocol}. GRIP $\le\tau$: GRIP runs that never exceed $\tau$. GRIP lower: seed pairs in which GRIP has the lower peak. GGW: median GGW without / with GRIP. (c)~Classifier curves of random forgetting (36 cells $\times$ 5 seeds, first three columns) and of class deletion (12 cells $\times$ 5 seeds, last three). Gap: curves whose retain accuracy drops more than $\tau$ below $a_0$. Back: of these, the curves that end within $\tau$ of $a_0$ at the run lengths of \cref{tab:cls_hparams}. GW: median GW over all curves of the group, in steps. Bold: the values used in the paper.}
  \label{tab:tau}
  \begin{minipage}[t]{0.48\textwidth}
  \begin{tabular*}{\linewidth}[t]{@{\extracolsep{\fill}}llrrrr@{}}
    \multicolumn{6}{@{}l}{\emph{(a) Evaluation noise of the frozen control (FID)}}\\
    \toprule
    Model / protocol & Scenario & $n$ & $\sigma$ & $3\sqrt{2}\sigma$ & $q_{99}$ \\
    \midrule
    SD1.5              & Imagenette  & 101 & 0.26 & 1.09 & 0.88 \\
                       & COCO        &  17 & 0.21 & 0.87 & 0.64 \\
                       & Celebrities & 145 & 0.18 & 0.76 & 0.66 \\
    FLUX.1-dev, ESD-x  & Imagenette  &  41 & 1.48 & 6.26 & 4.88 \\
                       & COCO        &  17 & 0.27 & 1.16 & 0.93 \\
                       & Celebrities &  17 & 0.27 & 1.14 & 0.96 \\
    FLUX.1-dev, UnHype & Imagenette  &  11 & 1.57 & 6.65 & 4.25 \\
                       & COCO        &  11 & 0.24 & 1.01 & 0.66 \\
                       & Celebrities &  61 & 0.30 & 1.27 & 1.15 \\
    \bottomrule
  \end{tabular*}
  \end{minipage}\hfill
  \begin{minipage}[t]{0.48\textwidth}
  \begin{tabular*}{\linewidth}[t]{@{\extracolsep{\fill}}lrrrrr@{}}
    \multicolumn{6}{@{}l}{\emph{(b) Generators, 45 seed pairs}}\\
    \toprule
    $\tau$ & Gap & Back & GRIP $\le\tau$ & GRIP lower & GGW \\
    \midrule
    2.5         & 45 & 16 & 15 & 45 & 268 / 30 \\
    \textbf{5}  & 45 & 36 & 45 & 45 & 130 / 0 \\
    7.5         & 43 & 39 & 45 & 45 & 57 / 0 \\
    10          & 39 & 35 & 45 & 45 & 42 / 0 \\
    \bottomrule
  \end{tabular*}\\[6pt]
  \begin{tabular*}{\linewidth}[t]{@{\extracolsep{\fill}}lrrrrrr@{}}
    \multicolumn{7}{@{}l}{\emph{(c) Classifiers}}\\
    \toprule
     & \multicolumn{3}{c}{Random (180)} & \multicolumn{3}{c}{Class (60)} \\
    \cmidrule(lr){2-4}\cmidrule(l){5-7}
    $\tau$ (pp) & Gap & Back & GW & Gap & Back & GW \\
    \midrule
    0.5          & 180 & 143 & 97 & 60 & 36 & 90 \\
    1.0          & 180 & 176 & 60 & 60 & 48 & 45 \\
    \textbf{1.3} & 180 & 180 & 52 & 60 & 53 & 35 \\
    2.0          & 172 & 172 & 43 & 55 & 49 & 30 \\
    3.0          & 163 & 163 & 32 & 50 & 46 & 22 \\
    5.0          & 152 & 152 & 25 & 44 & 44 & 16 \\
    \bottomrule
  \end{tabular*}
  \end{minipage}
\end{table*}

\paragraph{Evaluation schedule.} Generators are too costly to evaluate after every step (\cref{sec:framework}), so each setting uses one fixed schedule, shared by both arms (\cref{tab:eval_schedule}). In most settings it is denser early in training and coarser later.

\paragraph{Classifiers.} We evaluate the model after every optimizer step, without augmentation. At each step, accuracy on the retain and the forget set is measured independently. We report these instantaneous accuracies, not running or cumulative averages. In \cref{fig:scrub_curves}, the forget accuracy is reported as $\mathrm{UA}=1-\mathcal{A}_f$. The evaluation sets are given in \cref{appendix:sec_cls_setup}.

\paragraph{Endpoint metrics.} A conventional evaluation reads these quantities only at $\theta_T$. For classifiers, they are the forget accuracy $\mathcal{A}_f(\theta_T)$ and the retain accuracy $a_T$. For generators, they are the forget score, $\mathrm{FID}_r(\theta_T)$ and $\mathrm{CLIP}_r(\theta_T)$. We report the forget score at the end of training ($\phi_T$) and at the FID peak ($\phi_M$) in \cref{tab:forget}, and the final FID excess $\Delta\mathrm{FID}_T=\mathrm{FID}_r(\theta_T)-\mathrm{FID}_0$ in \cref{tab:ablation}.

\subsection{Stability-gap metrics}\label{appendix:sec_gap_metrics}
Following the continual evaluation protocol of De Lange \etal~\cite{delange2023continual}, three metrics describe the depth and duration of the gap along a trajectory (\cref{sec:retention_metrics}). They are computed per run and then averaged over seeds.

\paragraph{Classifiers ($\tau=1.3$\,pp).} \emph{Maximum transient forgetting} is the largest drop of retain accuracy below its initial value, and \emph{minimum retain performance} is the lowest retain accuracy during unlearning,
\begin{equation}
  \mathrm{MTF}=\max_{t\in\mathcal{T}}\bigl(a_0-a_t\bigr),\qquad
  \mathrm{MRP}=\min_{t\in\mathcal{T}}a_t.
\end{equation}
\emph{Gap width} is the longest run of consecutive steps $t',\dots,t''$ in $\{0,\dots,T\}$ with retain accuracy more than $\tau$ below $a_0$, and it is 0 if there is none. With $g_t=\mathbf{1}[a_t<a_0-\tau]$,
\begin{equation}
  \mathrm{GW}=\max_{t'\le t''}\,(t''-t'+1)\prod_{t=t'}^{t''}g_t.
\end{equation}

\paragraph{Generators ($\tau=5$ FID).} The same three views use retain FID and CLIP score. \emph{Maximum transient FID} is the largest FID excess over the original model. The \emph{minimum retain alignment} MRA is the lowest retain CLIP score, and $\mathrm{dMRA}=\mathrm{CLIP}_0-\mathrm{MRA}$,
\begin{align}
  \mathrm{MT\text{-}FID}&=\max_{t\in\mathcal{T}}\bigl(\mathrm{FID}_r(\theta_t)-\mathrm{FID}_0\bigr),\\
  \mathrm{dMRA}&=\mathrm{CLIP}_0-\min_{t\in\mathcal{T}}\mathrm{CLIP}_r(\theta_t).
\end{align}
For classifiers, $\mathcal{T}$ contains every optimizer step. For generators, it contains only the evaluation points, where FID and CLIP score are measured.
\emph{Generative gap width} counts the optimizer steps during which retain FID is more than $\tau$ above $\mathrm{FID}_0$. With $t_0=0$, each evaluation point above the threshold contributes the steps since the previous one,
\begin{equation}
  \mathrm{GGW}=\sum_{i=1}^{n}(t_i-t_{i-1})\,\mathbf{1}\bigl[\mathrm{FID}_r(\theta_{t_i})>\mathrm{FID}_0+\tau\bigr].
\end{equation}
GGW is therefore quantized by the evaluation schedule (\cref{tab:eval_schedule}). Unlike GW, it counts all steps above the threshold, not only the longest run.

\paragraph{Relation to endpoint metrics.} Since $\mathcal{T}$ includes the final step $T$, each worst-case metric bounds its endpoint counterpart: $\mathrm{MTF}\geq a_0-a_T$, $\mathrm{MRP}\leq a_T$, $\mathrm{MT\text{-}FID}\geq\Delta\mathrm{FID}_T$ and $\mathrm{dMRA}\geq\mathrm{CLIP}_0-\mathrm{CLIP}_r(\theta_T)$. The worst-case accuracy of De Lange \etal lower-bounds the final accuracy in the same way. GW and GGW have no endpoint counterpart.

\subsection{Choice of the tolerance \texorpdfstring{$\tau$}{tau}}\label{appendix:sec_tau}
The tolerances ($\tau=5$ FID, $\tau=1.3$\,pp) are fixed for the whole study and were set before any GRIP run was evaluated. They are meant to lie above the noise of the evaluation itself, so that a gap is unlikely to come from re-measuring an unchanged model. Since a gap is a difference of two evaluations, $\mathrm{FID}_r(\theta_t)-\mathrm{FID}_0$, we measure the noise of such differences. We then report how the results change with $\tau$.

\paragraph{Generators.} $\tau=5$ lies above the 99th percentile $q_{99}$ of the absolute difference between two evaluations of the frozen control under every protocol (\cref{tab:tau}a). The control re-evaluates $\theta_0$ 11 to 145 times per protocol with fresh generation seeds, whereas all evaluations of a run share their seeds (\cref{appendix:sec_eval_protocol}). The control therefore includes seed-to-seed variation that is held fixed along a trajectory. $q_{99}$ is at most 1.2 FID under every protocol except FLUX.1-dev on Imagenette, where it is 4.3 (UnHype protocol, $n=11$) and 4.9 (ESD-x protocol) and $3\sqrt{2}\sigma$ exceeds $\tau$. It is this noise that sets $\tau$, which exceeds $q_{99}$ there by 0.1 to 0.8 FID. The unmitigated gaps are unaffected, being an order of magnitude larger (mean MT-FID 62.4 and 52.1, \cref{tab:gen}), but the mean peaks with GRIP (4.1 and 4.8) lie within this noise. In these and a few other settings GRIP peaks within 1 FID of $\tau$, so the number of GRIP runs that stay within $\tau$ depends on its value (\cref{tab:tau}b). The lower peak with GRIP does not. It holds in all 45 seed pairs, and the setting means are 3 to 160 times lower (\cref{tab:gen}).

\paragraph{Classifiers.} Retain accuracy on a fixed set is deterministic, so any $\tau>0$ is above the evaluation noise. As a stricter check, we compare $\tau$ with the step-to-step fluctuation of retain accuracy once training has settled. This fluctuation is the standard deviation $\sigma$ over the last quarter of each run, median over seeds. $\tau=1.3$\,pp exceeds $3\sqrt{2}\,\sigma$ in 32 of the 36 random-forgetting cells, where a cell is one method, dataset, backbone and forget set. Three of the other four belong to SCRUB with ResNet-50 (CIFAR-100 at 5\% and 50\%, Imagenette at 10\%). There, retain accuracy is still rising over the last quarter, by 1.2, 21.0 and 1.0\,pp, so $\sigma$ measures the recovery rather than noise. With a linear trend removed, $3\sqrt{2}\,\sigma$ is 0.5 and 0.2\,pp at 5\% and 10\%, and 10.9\,pp at 50\%, where accuracy is still recovering steeply. In the fourth (SalUn with ResNet-50 on Imagenette at 10\%) it is 1.4\,pp. The drops in these four cells are far larger: MTF is 98.4, 99.5, 39.0 and 11.8\,pp (\cref{tab:cls_gap_metrics}).

\paragraph{Sensitivity.} The existence of the gap and the lower peak with GRIP do not hinge on these values. The share of gaps that the endpoint hides and the number of GRIP runs that stay within $\tau$ do (\cref{tab:tau}b,\,c), and the former also depends on the run length (\cref{appendix:sec_hyperparameters}). MT-FID, dMRA, MTF and MRP are defined without $\tau$ (\cref{appendix:sec_gap_metrics}). Only the widths (GW, GGW), RC and the counts in \cref{tab:tau} involve it. For generators, all 45 unmitigated runs open a gap for $\tau\le5$ and 39 still do at $\tau=10$, and GRIP has the lower peak in all 45 seed pairs at every $\tau$. At $\tau=2.5$, which lies below the evaluation noise of FLUX.1-dev on Imagenette, 30 GRIP runs exceed $\tau$, but median GGW still falls from 268 to 30 steps. For classifiers, all 180 random-forgetting curves open a gap for $\tau\le1.3$\,pp and 152 still do at $5$\,pp. Their median GW falls smoothly with $\tau$, with no step at the chosen value.

\section{Additional results on concept erasure}\label{appendix:sec_erasure_results}
This section extends the concept-erasure results of the main paper (\cref{sec:experiments}).

\subsection{Recovery cost and retain terms}\label{appendix:sec_recovery_retain}
\begin{figure}[!t]
  \centering
  \includegraphics[width=\linewidth]{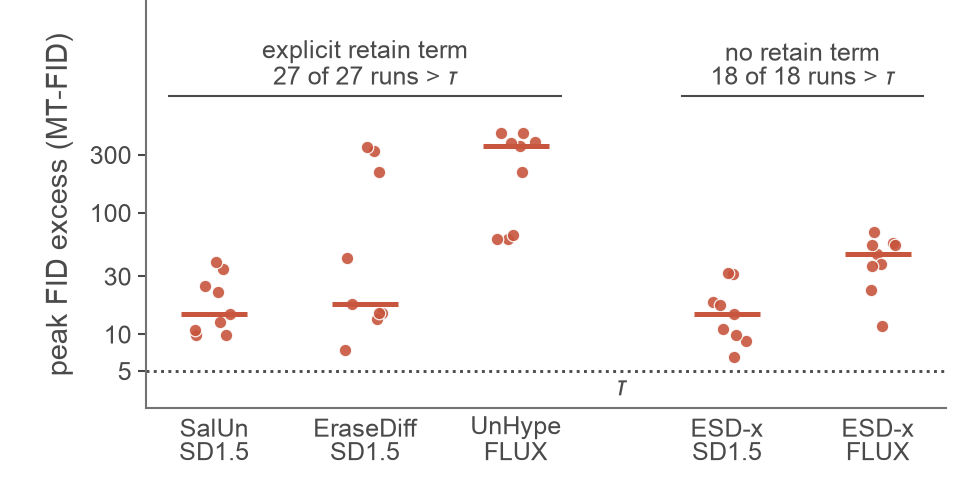}
  \caption{\textbf{Explicit retain terms do not prevent the gap.} MT-FID of each of the 45 unmitigated runs on a log scale, grouped into methods with and without an explicit retain term. With: SalUn and EraseDiff on SD1.5, UnHype on FLUX.1-dev. Without: ESD-x on SD1.5 and FLUX.1-dev. Bars: medians. Dotted: $\tau=5$.}
  \label{fig:retain_terms}
\end{figure}

\paragraph{Recovery costs updates.} Without GRIP, runs erase the concept early, typically at or before the FID peak (\cref{appendix:sec_forget}), but their retain FID returns much later. The median recovery cost RC (\cref{eq:rc}) over the 45 runs is 24\% of the updates, which these runs spend recovering retain quality after the concept is already erased (shaded in \cref{fig:recovery}). The value holds for the run lengths of \cref{tab:protocol} (\cref{appendix:sec_hyperparameters}). Of the 45 runs, 43 return within $\tau$ at least once after their peak. The other two enter the median with $t_{\text{rec}}=T$, which makes their RC a lower bound. \Cref{fig:recovery} follows, over training progress, the share of runs that have erased the concept (dashed). The solid curve is the share that have erased it and whose retain FID has returned within $\tau$ at least once after its peak. A run that returns and later leaves $\tau$ again still counts. The solid curve of the base methods therefore ends above the 36 of 45 runs that end within $\tau$. With GRIP, runs reach erasure later (median 7.5\% against 5.0\% of the updates). Yet no GRIP run opens a gap, and RC is 0 for all. Half of the GRIP runs are therefore erased and within $\tau$ after 7.5\% of the updates. Half of the base-method runs reach this state only after 30.0\%. The solid curve of GRIP lies on or above theirs throughout, although theirs also counts runs that later leave $\tau$ again.
A run counts as erased once its forget score reaches $\phi^\ast=\tilde\phi_T+0.1\,(\tilde\phi_0-\tilde\phi_T)$. Here $\tilde\phi_0$ and $\tilde\phi_T$ are the medians over the three unmitigated runs of the setting at step 0 and at the end of training. The run has then achieved 90\% of the final drop of the base method. The first evaluation step at which this holds is $t_{\text{erase}}$ in \cref{eq:rc}. The same threshold applies to both arms and all 90 runs reach it, so $t_{\text{erase}}$ is defined for every run.

\begin{figure*}[!tp]
  \centering
  \includegraphics[width=\textwidth]{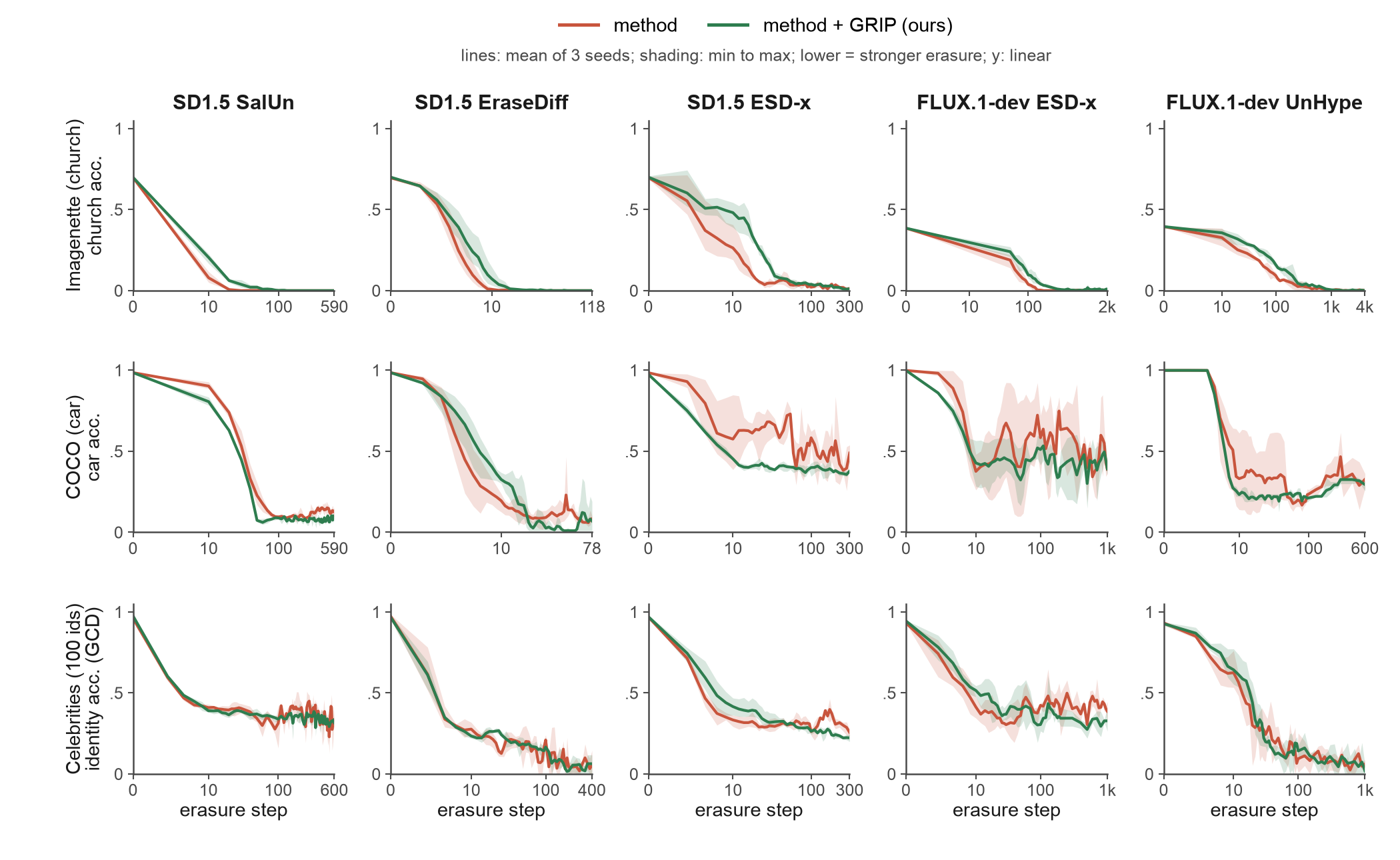}
  \caption{\textbf{Erasure along training, with and without GRIP.} Forget score of every setting over the erasure steps, on a symmetric log horizontal axis. Lower is stronger erasure. Rows: scenarios. Columns: method and model. Imagenette: church accuracy of the ResNet-50. COCO: CLIP probability of \emph{car} (labelled car acc.). Celebrities: GCD accuracy on the erased identities (\cref{appendix:sec_eval_protocol}). Lines: mean of three seeds. Shading: min to max.}
  \label{fig:erasure}
\end{figure*}

\begin{table*}[!tp]
\centering
\footnotesize
\setlength{\tabcolsep}{3pt}
\renewcommand{\arraystretch}{1.08}
\caption{\textbf{GRIP preserves final erasure.} Forget score of every setting at the FID peak of each run ($\phi_M$) and at the end of training ($\phi_T$). Lower is stronger erasure. Imagenette: church accuracy of an ImageNet ResNet-50. COCO: CLIP probability of \emph{car}. Celebrities: GCD accuracy on the erased identities, as in MACE (\cref{appendix:sec_eval_protocol}). $\theta_0$: score of the original model (step 0). Mean over three seeds, $\pm$ standard deviation. Shaded: method + GRIP (ours).}
\label{tab:forget}
\begin{tabular}{@{}l@{\hspace{8pt}}rr@{\hspace{8pt}}rr@{\hspace{8pt}}rr@{}}
\toprule
Method & \multicolumn{2}{c}{Imagenette (church)} & \multicolumn{2}{c}{COCO (car)} & \multicolumn{2}{c}{Celebrities (100 identities)} \\
\cmidrule(lr){2-3}\cmidrule(lr){4-5}\cmidrule(lr){6-7}
 & $\phi_M$ & $\phi_T\downarrow$ & $\phi_M$ & $\phi_T\downarrow$ & $\phi_M$ & $\phi_T\downarrow$ \\
\midrule
\multicolumn{7}{@{}l}{\textit{SD1.5}}\\
$\theta_0$ & \multicolumn{2}{c}{0.70} & \multicolumn{2}{c}{0.985} & \multicolumn{2}{c}{0.97} \\
SalUn & 0.00\pmsd{0.00} & 0.00\pmsd{0.00} & 0.17\pmsd{0.10} & 0.13\pmsd{0.03} & 0.32\pmsd{0.05} & 0.33\pmsd{0.07} \\
\rowcolor{gripshade} \quad + GRIP (ours) & 0.01\pmsd{0.01} & 0.00\pmsd{0.00} & 0.06\pmsd{0.02} & 0.08\pmsd{0.01} & 0.31\pmsd{0.07} & 0.32\pmsd{0.02} \\
EraseDiff & 0.00\pmsd{0.00} & 0.00\pmsd{0.00} & 0.08\pmsd{0.04} & 0.08\pmsd{0.02} & 0.05\pmsd{0.08} & 0.05\pmsd{0.08} \\
\rowcolor{gripshade} \quad + GRIP (ours) & 0.00\pmsd{0.00} & 0.00\pmsd{0.00} & 0.01\pmsd{0.00} & 0.07\pmsd{0.10} & 0.01\pmsd{0.02} & 0.06\pmsd{0.06} \\
ESD-x & 0.03\pmsd{0.00} & 0.01\pmsd{0.01} & 0.37\pmsd{0.07} & 0.49\pmsd{0.05} & 0.35\pmsd{0.10} & 0.26\pmsd{0.02} \\
\rowcolor{gripshade} \quad + GRIP (ours) & 0.11\pmsd{0.16} & 0.01\pmsd{0.01} & 0.39\pmsd{0.03} & 0.38\pmsd{0.01} & 0.28\pmsd{0.05} & 0.22\pmsd{0.02} \\
\midrule
\multicolumn{7}{@{}l}{\textit{FLUX.1-dev}}\\
$\theta_0$ & \multicolumn{2}{c}{0.39} & \multicolumn{2}{c}{0.999} & \multicolumn{2}{c}{0.93} \\
ESD-x & 0.00\pmsd{0.00} & 0.00\pmsd{0.00} & 0.40\pmsd{0.13} & 0.39\pmsd{0.04} & 0.30\pmsd{0.04} & 0.39\pmsd{0.06} \\
\rowcolor{gripshade} \quad + GRIP (ours) & 0.04\pmsd{0.04} & 0.01\pmsd{0.01} & 0.36\pmsd{0.16} & 0.39\pmsd{0.05} & 0.30\pmsd{0.16} & 0.33\pmsd{0.07} \\
UnHype & 0.02\pmsd{0.03} & 0.00\pmsd{0.00} & 0.18\pmsd{0.04} & 0.33\pmsd{0.05} & 0.12\pmsd{0.12} & 0.06\pmsd{0.02} \\
\rowcolor{gripshade} \quad + GRIP (ours) & 0.15\pmsd{0.11} & 0.00\pmsd{0.00} & 0.77\pmsd{0.40} & 0.29\pmsd{0.03} & 0.16\pmsd{0.03} & 0.02\pmsd{0.03} \\
\bottomrule
\end{tabular}
\end{table*}

\paragraph{Retain terms do not prevent the gap.} At the retain weights of \cref{tab:protocol}, every one of the 45 unmitigated runs exceeds $\tau$, whether or not its method has an explicit retain term. This holds for all 27 runs of SalUn, EraseDiff and UnHype, which have one, and for all 18 runs of ESD-x, which has none (\cref{fig:retain_terms}, MT-FID per run). The gap is therefore neither an artifact of individual seeds nor specific to methods without a retain term.

\begin{table}[!t]
\centering
\scriptsize
\setlength{\tabcolsep}{2pt}
\renewcommand{\arraystretch}{1.08}
\caption{\textbf{Ablation of GRIP: distillation vs. data target, and scale of the distillation gradient} (SalUn on SD1.5). The added gradient $g_d$ targets the prediction of the frozen $\theta_0$ (GRIP) or the data target $y_s$ (data target). It is rescaled by $\lambda$ (\cref{eq:combine}, \cref{alg:grip}), or by $0.5\lambda$ and $2\lambda$ in two variants. The SalUn and GRIP rows are the main-study runs. $\Delta$FID$_T$: final FID excess. $\phi_T$: forget score of the erased concept at the end of training. MT-FID, dMRA and GGW (in steps, $\tau=5$) as in \cref{tab:gen} (\cref{appendix:sec_gap_metrics}). Shaded: the GRIP variant of the main study. Mean over seeds 42 to 44, $\pm$ standard deviation. Every variant ends within $\tau$ in all seeds.}
\label{tab:ablation}
\begin{tabular}{@{}lrrrrr@{}}
\toprule
Variant & MT-FID$\downarrow$ & dMRA$\downarrow$ & GGW$\downarrow$ & $\Delta$FID$_T$ & $\phi_T\downarrow$ \\
\midrule
\multicolumn{6}{@{}l}{\textit{Imagenette (church)}} \\
SalUn & 15.8\pmsd{8.0} & 1.39\pmsd{0.44} & 110\pmsd{53} & 0.7\pmsd{1.2} & 0.00\pmsd{0.00} \\
\quad + data target & 3.9\pmsd{0.5} & 0.71\pmsd{0.23} & 0\pmsd{0} & 0.2\pmsd{2.2} & 0.00\pmsd{0.00} \\
\quad + GRIP, $0.5\lambda$ & 1.6\pmsd{0.3} & 0.28\pmsd{0.01} & 0\pmsd{0} & $-0.1$\pmsd{1.2} & 0.00\pmsd{0.00} \\
\rowcolor{gripshade} \quad + GRIP (ours), $\lambda$ & 1.5\pmsd{0.8} & 0.22\pmsd{0.01} & 0\pmsd{0} & $-0.1$\pmsd{0.8} & 0.00\pmsd{0.00} \\
\quad + GRIP, $2\lambda$ & 1.6\pmsd{0.2} & 0.27\pmsd{0.02} & 0\pmsd{0} & 0.4\pmsd{0.3} & 0.00\pmsd{0.00} \\
\midrule
\multicolumn{6}{@{}l}{\textit{COCO (car)}} \\
SalUn & 11.8\pmsd{2.5} & 1.93\pmsd{0.17} & 70\pmsd{0} & 1.7\pmsd{0.6} & 0.13\pmsd{0.03} \\
\quad + data target & 2.2\pmsd{0.6} & 0.67\pmsd{0.08} & 0\pmsd{0} & 1.0\pmsd{0.3} & 0.18\pmsd{0.01} \\
\quad + GRIP, $0.5\lambda$ & 1.0\pmsd{0.2} & 0.32\pmsd{0.03} & 0\pmsd{0} & 0.6\pmsd{0.1} & 0.13\pmsd{0.01} \\
\rowcolor{gripshade} \quad + GRIP (ours), $\lambda$ & 0.7\pmsd{0.2} & 0.23\pmsd{0.02} & 0\pmsd{0} & 0.3\pmsd{0.0} & 0.08\pmsd{0.01} \\
\quad + GRIP, $2\lambda$ & 0.7\pmsd{0.2} & 0.20\pmsd{0.01} & 0\pmsd{0} & 0.2\pmsd{0.1} & 0.22\pmsd{0.02} \\
\bottomrule
\end{tabular}
\end{table}

\subsection{Erasure with and without GRIP}\label{appendix:sec_forget}
GRIP preserves the final erasure (\cref{tab:forget}). At the end of training ($\phi_T$), it reaches an equal or lower forget score than the base method in 13 of the 15 settings. In the other two, its score is higher by 0.01. These are SD1.5 EraseDiff on celebrities (0.06 vs.\ 0.05) and FLUX.1-dev ESD-x on Imagenette (0.01 vs.\ 0.00). The largest differences favor GRIP: SD1.5 ESD-x on COCO (0.38 vs.\ 0.49), FLUX.1-dev ESD-x on celebrities (0.33 vs.\ 0.39) and SD1.5 SalUn on COCO (0.08 vs.\ 0.13).

\begin{figure*}[!t]
  \centering
  \includegraphics[width=1\linewidth]{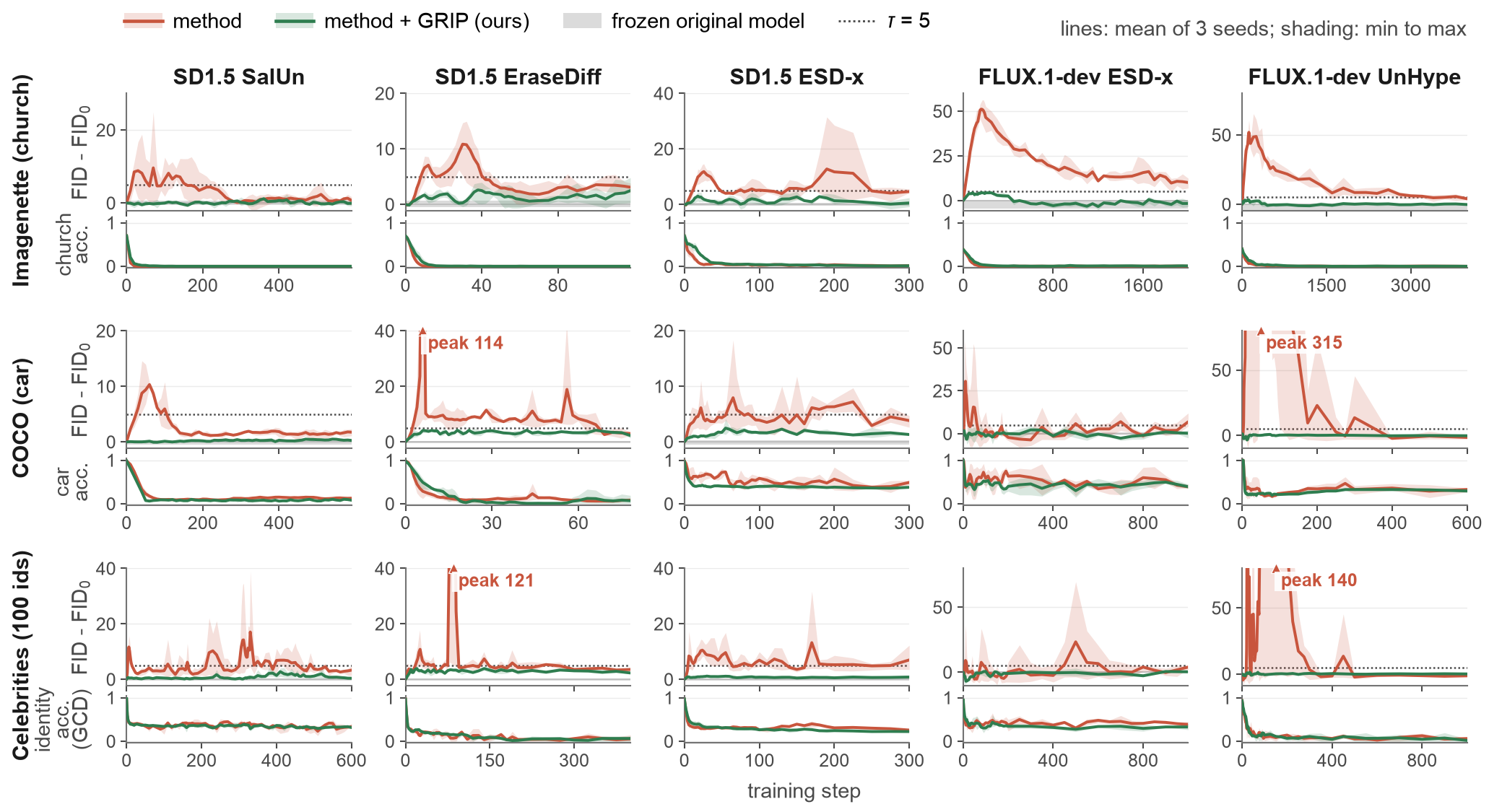}
  \caption{\textbf{The stability gap appears in all 15 settings, while GRIP keeps retain FID within the tolerance $\tau$.}
  Upper panels: change in retain FID, $\mathrm{FID}_r-\mathrm{FID}_0$, throughout unlearning for the base method (red) and its GRIP-enhanced variant (green). The grey band shows the range of retain FID obtained by repeatedly evaluating the frozen original model $\theta_0$ (\cref{appendix:sec_scenarios}), and the dotted line marks the tolerance $\tau=5$. Lower panels: recognizer scores for the target concept, where lower values indicate stronger erasure. The scores are church accuracy, car CLIP probability and identity GCD accuracy, labelled acc. Lines show the mean over three seeds, and shaded regions indicate the minimum and maximum. Arrows mark peaks of the mean curve that exceed the plot range. MT-FID in \cref{tab:gen} averages the peaks of the individual runs and is higher where they peak at different steps. The red curves show substantial transient retention degradation, which is mitigated by GRIP. In most settings this degradation is hidden by endpoint evaluation, which captures only the final value at the right edge of each panel. In total, 36 of the 45 unmitigated runs end within $\tau$ (\cref{tab:protocol}).}
  \label{fig:curves}
\end{figure*}

\paragraph{Erasure along training.} \Cref{fig:erasure} shows the whole trajectories, and \cref{fig:curves} shows them below the retain FID of the same runs. In most settings the two arms follow similar curves. On Imagenette the score of GRIP falls slightly later. On COCO, GRIP makes the score of SD1.5 ESD-x and FLUX.1-dev UnHype fluctuate less. There, the score of SD1.5 ESD-x is lower with GRIP along the run and at its end.
Without GRIP, the base methods have already erased the concept at the FID peak about as strongly as at the end of training, with $\phi_M$ within 0.15 of $\phi_T$ in all 15 settings. In 41 of the 45 unmitigated runs, the erasure threshold $\phi^\ast$ (\cref{appendix:sec_recovery_retain}) is reached at or before the FID peak. With GRIP, retain FID stays within $\tau$ of $\mathrm{FID}_0$, so its peak is shallow. Since $\phi_M$ is read at each run's own peak, its value with GRIP (\eg, 0.77 for UnHype on COCO) is not comparable with that of the base method.

\paragraph{Strength of erasure per scenario.} On COCO and celebrities, how strongly the concept is erased depends on the base method. The ranges below hold with and without GRIP.
\emph{Imagenette:} the church accuracy falls from 0.70 on SD1.5 and 0.39 on FLUX.1-dev to at most 0.01 for every method, against a chance level of 0.001.
\emph{COCO:} the original model scores 0.985 on SD1.5 and 0.999 on FLUX.1-dev. SalUn and EraseDiff lower the mean car score to 0.07 to 0.13, a clear average preference for the car-free prototype. ESD-x and UnHype end between 0.29 and 0.49, below the score of equal probability (0.5) but well above SalUn and EraseDiff. The score is a mean probability and does not say whether individual images still contain a car. For context, MACE reports that ESD-x keeps 59.68\% CLIP accuracy on \emph{automobile}, against 95.75\% for the original model. This is a different statistic from our mean probability, but it also points to incomplete erasure of this concept by ESD-x.
\emph{Celebrities:} on the original model, GCD recognizes the erased identity in 0.97 of the images for SD1.5 and 0.93 for FLUX.1-dev. EraseDiff and UnHype lower this to at most 0.06. SalUn and ESD-x end between 0.22 and 0.39, erasing the 100 identities only partially. For SalUn, which scores 0.33 on SD1.5, this is close to the GCD accuracy of 0.363 that Suriyakumar \etal~\cite{suriyakumar2024unstable} report for SalUn on the same 100 celebrities with Stable Diffusion v1.4, measured directly after erasure. Partial erasure of this set by SalUn is therefore also reported elsewhere.

\subsection{Ablation of GRIP}\label{appendix:sec_ablation}
GRIP distills the prediction of the frozen $\theta_0$ on retain data instead of fitting the data targets, with the distillation gradient rescaled to the running norm of the unlearning gradient (\cref{sec:grip}). We test two variations of it on SalUn for SD1.5 on Imagenette and COCO, with the three training seeds and the protocol of the main study (\cref{tab:ablation}). The first variation, \emph{data target}, replaces the teacher prediction $f_{\theta_0}$ in line~4 of \cref{alg:grip} by the data target $y_s$ of the pretraining loss (\cref{eq:gen_loss}), with the same balancing. The second multiplies the rescaled distillation gradient by $0.5$ or $2$ ($0.5\lambda$ and $2\lambda$).

\paragraph{Distillation vs.\ data target.} Replaying the data target with the same balancing also removes the gap width, with GGW 0 in all seeds. However, it leaves a 2.6 to 3.1 times larger transient and a larger alignment drop than the teacher target. MT-FID is 3.9 vs.\ 1.5 on Imagenette and 2.2 vs.\ 0.7 on COCO, and dMRA is 0.71 vs.\ 0.22 and 0.67 vs.\ 0.23. On COCO it also ends with a higher FID excess (1.0 vs.\ 0.3) and erases \emph{car} slightly less than the unmitigated run (final forget score 0.18 vs.\ 0.13). Both variants draw from the same pool $\mathcal{P}$, which SalUn's own retain term also uses, at the same gradient scale. The difference therefore comes from the teacher target and not from additional retain data.

\paragraph{Scaling the distillation gradient.} Multiplying the distillation gradient by 0.5 or 2 changes the gap metrics little. MT-FID differs from that of GRIP by at most 0.3 and dMRA by at most 0.1. On Imagenette, MT-FID is 1.6 and 1.6 vs.\ 1.5, and on COCO it is 1.0 and 0.7 vs.\ 0.7. Every run ends within $\tau$. The one visible effect is on erasure on COCO. There, the final forget score is 0.08 with GRIP, 0.13 with the factor 0.5 and without GRIP, and 0.22 with the factor 2.

\begin{figure}[!t]
  \centering
  \includegraphics[width=\linewidth]{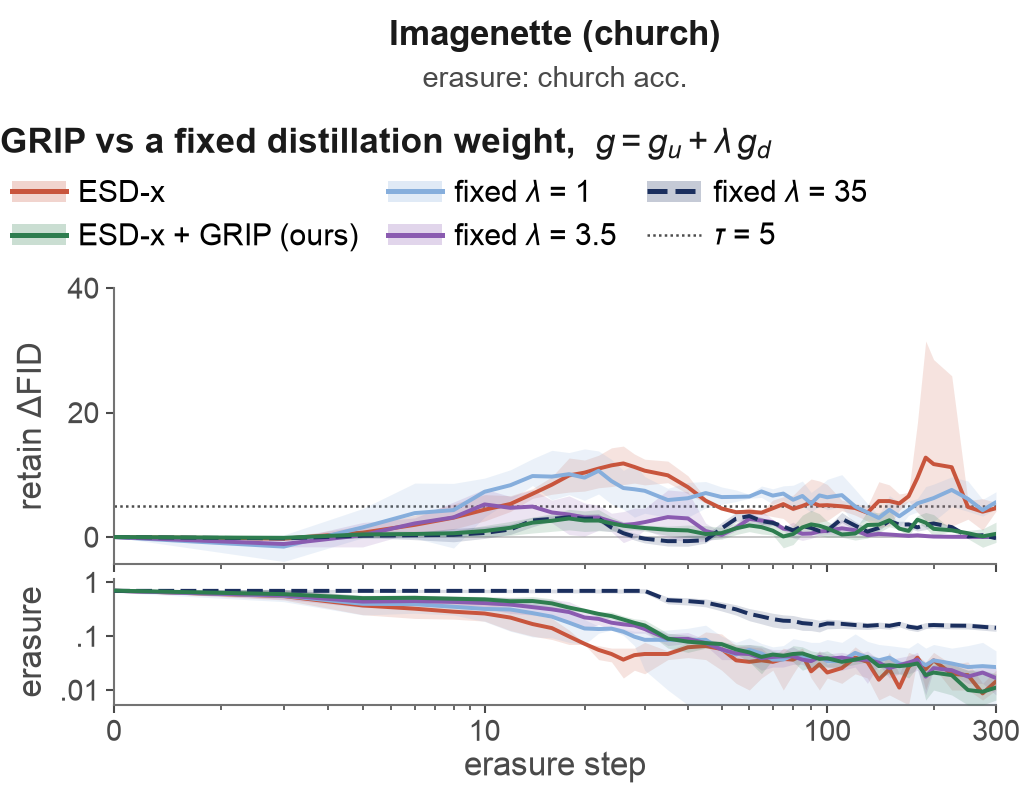}
  \caption{\textbf{A fixed distillation weight does not give both stable retention and erasure.} ESD-x on SD1.5 on Imagenette with $g=g_u+\lambda g_d$ and a constant $\lambda$, compared with ESD-x and with GRIP, which sets $\lambda$ adaptively (\cref{eq:combine}). Upper panel: change in retain FID, $\mathrm{FID}_r-\mathrm{FID}_0$. Dotted: $\tau=5$. Lower panel: church accuracy on a log scale, where lower is stronger erasure. Horizontal axis: erasure steps on a symmetric log scale. Lines: mean over seeds 42 to 44. Shading: min to max.}
  \label{fig:fixed_lambda}
\end{figure}

\paragraph{Fixed distillation weight.} A constant weight in place of the balancing of \cref{eq:combine} does not give both stable retention and erasure (\cref{fig:fixed_lambda}). We run ESD-x on SD1.5 on Imagenette with $g=g_u+\lambda g_d$ and a constant $\lambda\in\{1,3.5,35\}$, where 3.5 is the median of the adaptive $\lambda$ of GRIP over the steps of all three runs. The ESD-x and GRIP runs are those of the main study (\cref{tab:gen,tab:forget}). ESD-x alone has an MT-FID of $18.3\pm11.8$ (mean $\pm$ standard deviation over seeds). With $\lambda=1$, MT-FID is still $11.5\pm2.5$ and retain FID exceeds $\tau$ in all three seeds. With $\lambda=35$, MT-FID is $3.7\pm0.4$ and no seed exceeds $\tau$. However, the church accuracy is still $0.14\pm0.02$ at the end of training, against $0.03\pm0.03$ for $\lambda=1$ and $0.02\pm0.01$ for $\lambda=3.5$. The median weight $\lambda=3.5$ thus keeps the erasure, but its MT-FID is $7.3\pm0.6$ and again all three seeds exceed $\tau$. The three seeds peak at steps 10, 14 and 18, so the mean curve in \cref{fig:fixed_lambda} only reaches about $\tau$. This is the phase in which a fixed weight is expected to fail, because the distillation gradient vanishes at $\theta_0$ (\cref{sec:grip}). The adaptive $\lambda$ is 0 at the first step, where $g_d=0$ (\cref{alg:grip}), and then reaches 47 and 19 at the second step of two of the three runs. Over all steps after the first, its 5th and 95th percentiles are 1.4 and 7.3. A single constant therefore cannot match it, since 3.5 is too small at the start and 35 is too large afterwards. GRIP gives both. Its MT-FID is $3.9\pm1.1$ and no seed exceeds $\tau$, as with $\lambda=35$. Yet its final church accuracy is $0.01\pm0.01$, the same as that of ESD-x.

\begin{figure}[!t]
  \centering
  \includegraphics[width=\linewidth]{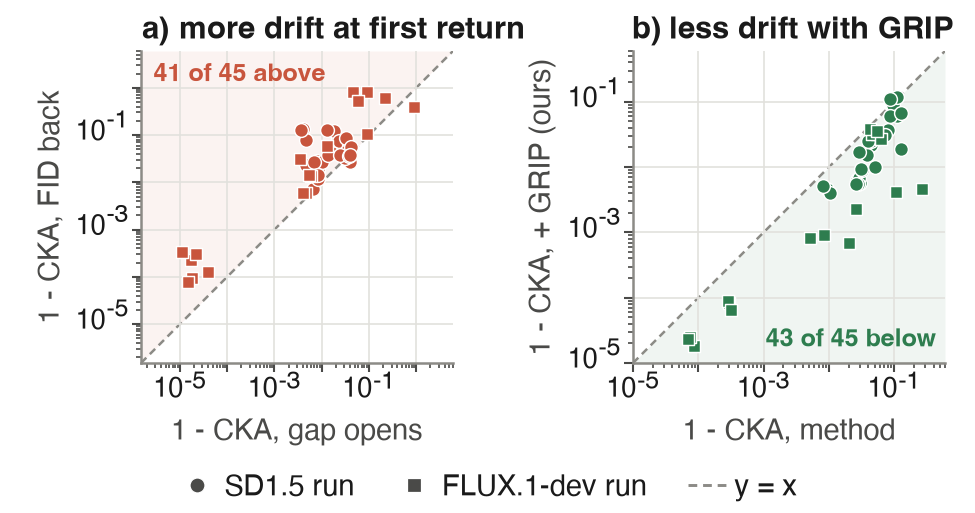}
  \caption{\textbf{A recovered FID hides representation drift, and GRIP limits it.}
  Drift: $1-\mathrm{CKA}$ of retained-image activations to $\theta_0$, median over blocks and three timesteps. (a)~Drift when the gap opens vs.\ at the first return of FID (or the closest approach), 45 unmitigated runs. (b)~Drift at the end of training without vs.\ with GRIP, 45 seed pairs (median ratio 0.39). Circles: SD1.5 runs. Squares: FLUX.1-dev runs. Here ``method'' is the base method without GRIP.}
  \label{fig:repr}
\end{figure}

\subsection{Representation drift}\label{appendix:sec_repr}
\paragraph{Probe.} At every evaluation point, we run the current denoiser on a fixed probe of 512 real retain images. The images are taken from the FID references and are thus disjoint from the retain pool $\mathcal{P}$. They are spread approximately evenly over the nine retained Imagenette classes, or are car-free COCO images for COCO and celebrities, and no image is used twice. We encode them once with the VAE and pair them with their prompts and with fixed noise draws from a dedicated seed stream. The diffusion timesteps are 100, 500 and 900, or the corresponding fractions of the flow schedule for FLUX.1-dev. We store the mean-pooled activations of every U-Net block for SD1.5 (down blocks 0 to 3, mid block, up blocks 0 to 3) and, for FLUX.1-dev, the output and the attention output of double-stream blocks 0, 9 and 18 and single-stream blocks 0, 18 and 37 (12 per timestep). This gives 27 layer and timestep keys per checkpoint for SD1.5 and 36 for FLUX.1-dev. The drift of a key is $1-\mathrm{CKA}$, with linear CKA~\cite{kornblith2019similarity} between the activations of $\theta_0$ and of the checkpoint on the same 512 inputs. Its half-sampling standard error is 0.0001 to 0.003. The run-level drift in \cref{fig:drift} and \cref{fig:repr} is the median over keys. GRIP runs are read at the same evaluation steps as their unmitigated counterpart.

\paragraph{A recovered FID hides drift.} FID observes only the outputs, so a recovered FID need not mean a recovered model. In 41 of 45 unmitigated runs, drift is larger when FID first returns within $\tau=5$ (or comes closest) than when the gap opens (\cref{fig:repr}a). FID thus recovers while the model moves further from $\theta_0$. \Cref{fig:drift} follows three of these runs along training. Although GRIP anchors only the outputs on retained inputs, it reduces the end-of-training drift in 43 of 45 seed pairs (median ratio 0.39, \cref{fig:repr}b).

\begin{figure}[!t]
  \centering
  \includegraphics[width=\linewidth]{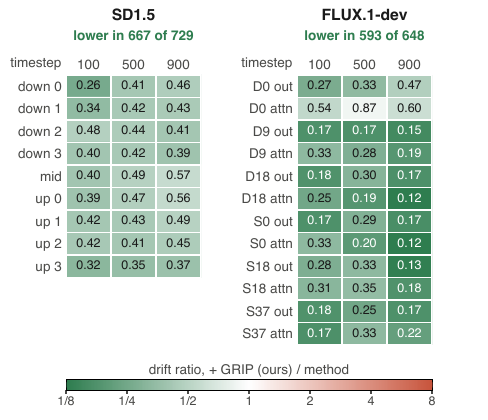}
  \caption{\textbf{GRIP reduces median representation drift in every probed block and at every probed noise level.} Ratio of the end-of-training drift $1-\mathrm{CKA}$ to $\theta_0$ with GRIP to that of the same seed without it, per probe key. Median over seed pairs, 27 for SD1.5 and 18 for FLUX.1-dev. Rows: SD1.5 U-Net blocks, and FLUX.1-dev double-stream (D) and single-stream (S) transformer blocks at their output and attention output. Columns: probe timestep (noise level). Green (below 1): less drift with GRIP.}
  \label{fig:id_layers}
\end{figure}

\paragraph{GRIP reduces median drift in every probed block and at every probed noise level.} \Cref{fig:id_layers} resolves the end-of-training drift ratio of \cref{fig:repr}b by key. Every cell lies below 1, with values of 0.26 to 0.57 for SD1.5 and 0.12 to 0.87 for FLUX.1-dev. GRIP has less drift in 667 of 729 SD1.5 and 593 of 648 FLUX.1-dev key and seed-pair cells. The reduction is not localized. Across seed pairs, no timestep is consistently protected more than another (Kendall's $W=0.01$ in both models), and neither is any SD1.5 block ($W=0.07$). Here $W$ is 0 when seed pairs do not agree on the ordering and 1 when they fully agree. Only the FLUX.1-dev blocks are ordered consistently ($W=0.44$), because of the first double-stream block. At its attention output, GRIP is lower in only 9 to 11 of 18 pairs (median ratio 0.54 to 0.87), so reductions vary across pairs there. However, this block barely moves. Its median $1-\mathrm{CKA}$ is 0.0013 without GRIP, against 0.0083 over all FLUX.1-dev keys.

\begin{table*}[!t]
\centering
\footnotesize
\setlength{\tabcolsep}{4.5pt}
\renewcommand{\arraystretch}{1.05}
\caption{\textbf{Stability-gap metrics and final unlearning accuracy of classifier unlearning with SalUn and SCRUB.}
MTF: largest drop of retain accuracy below its pre-unlearning value $a_0$ (pp). GW: longest run of consecutive optimizer steps with retain accuracy more than $\tau=1.3$\,pp below $a_0$. MRP: lowest retain accuracy during unlearning (\%). UA: unlearning accuracy at the end of unlearning (\cref{sec:exp_gap}). R-18: ResNet-18. R-50: ResNet-50. ViT: ViT-B/16. Class: class deletion. Random: random forgetting of 5, 10 or 50\% of the training set. Mean over five seeds. Retain accuracy is measured on the test images of the retained classes for class deletion and on retained training images for random forgetting (\cref{appendix:sec_cls_setup}). Shading grows with the severity of the gap, on a scale shared by both methods.}
\label{tab:cls_gap_metrics}
\begin{tabular}{@{}ll@{\hspace{8pt}}*{3}{r}@{\hspace{11pt}}*{3}{r}@{\hspace{11pt}}*{3}{r}@{\hspace{11pt}}*{3}{r}@{}}
\toprule
& & \multicolumn{3}{c}{\cellcolor{hdr}MTF (pp) $\downarrow$}
  & \multicolumn{3}{c}{\cellcolor{hdr}GW (steps) $\downarrow$}
  & \multicolumn{3}{c}{\cellcolor{hdr}MRP (\%) $\uparrow$}
  & \multicolumn{3}{c}{\cellcolor{hdr}UA (\%) $\uparrow$} \\
\cmidrule(lr){3-5}\cmidrule(lr){6-8}\cmidrule(lr){9-11}\cmidrule(lr){12-14}
Dataset & Forget set & R-18 & R-50 & ViT & R-18 & R-50 & ViT & R-18 & R-50 & ViT & R-18 & R-50 & ViT \\
\midrule
\multicolumn{14}{@{}l}{\emph{SalUn}}\\
\addlinespace[1pt]
\multirow{4}{*}{CIFAR-100}
 & Class
 & 2.4 & \cellcolor{sev!11}16.3 & \cellcolor{sev!14}20.7
 & \cellcolor{sev!15}33 & \cellcolor{sev!15}34 & \cellcolor{sev!44}98
 & 77.0 & \cellcolor{sev!11}65.0 & \cellcolor{sev!14}72.0
 & 99.0 & 99.2 & 92.2 \\
\addlinespace[2pt]
 & Random 5\%
 & \cellcolor{sev!7}9.5 & 1.9 & 2.3
 & \cellcolor{sev!12}26 & \cellcolor{sev!12}27 & \cellcolor{sev!8}18
 & \cellcolor{sev!7}90.5 & 98.0 & 95.5
 & 51.4 & 31.6 & 7.4 \\
 & Random 10\%
 & \cellcolor{sev!13}19.0 & \cellcolor{sev!4}5.6 & 3.1
 & \cellcolor{sev!12}26 & \cellcolor{sev!33}73 & \cellcolor{sev!7}16
 & \cellcolor{sev!13}81.0 & \cellcolor{sev!4}94.4 & 94.6
 & 45.2 & 21.5 & 6.8 \\
 & Random 50\%
 & \cellcolor{sev!59}83.9 & \cellcolor{sev!48}68.0 & \cellcolor{sev!25}35.9
 & \cellcolor{sev!41}92 & \cellcolor{sev!6}13 & \cellcolor{sev!26}58
 & \cellcolor{sev!59}16.1 & \cellcolor{sev!48}31.9 & \cellcolor{sev!25}61.9
 & 11.0 & 11.3 & 14.4 \\
\midrule
\multirow{4}{*}{Imagenette}
 & Class
 & \cellcolor{sev!5}7.4 & \cellcolor{sev!15}21.9 & 4.8
 & \cellcolor{sev!40}89 & \cellcolor{sev!11}24 & \cellcolor{sev!11}24
 & \cellcolor{sev!5}92.1 & \cellcolor{sev!15}78.0 & 94.7
 & 93.2 & 91.5 & 93.8 \\
\addlinespace[2pt]
 & Random 5\%
 & 3.6 & \cellcolor{sev!7}10.7 & \cellcolor{sev!18}25.4
 & \cellcolor{sev!7}16 & \cellcolor{sev!10}22 & \cellcolor{sev!33}74
 & 95.5 & \cellcolor{sev!7}89.1 & \cellcolor{sev!18}74.6
 & 65.2 & 10.6 & 32.9 \\
 & Random 10\%
 & \cellcolor{sev!11}15.6 & \cellcolor{sev!8}11.8 & \cellcolor{sev!5}7.0
 & \cellcolor{sev!13}28 & \cellcolor{sev!27}61 & \cellcolor{sev!13}28
 & \cellcolor{sev!11}83.5 & \cellcolor{sev!8}88.1 & \cellcolor{sev!5}92.9
 & 55.8 & 10.4 & 18.7 \\
 & Random 50\%
 & \cellcolor{sev!57}81.1 & \cellcolor{sev!21}30.4 & \cellcolor{sev!36}51.6
 & \cellcolor{sev!5}11 & \cellcolor{sev!17}38 & \cellcolor{sev!15}34
 & \cellcolor{sev!57}18.0 & \cellcolor{sev!21}69.5 & \cellcolor{sev!36}48.4
 & 32.3 & 11.0 & 64.2 \\
\midrule
\multicolumn{14}{@{}l}{\emph{SCRUB}}\\
\addlinespace[1pt]
\multirow{4}{*}{CIFAR-100}
 & Class
 & \cellcolor{sev!12}16.8 & \cellcolor{sev!12}17.2 & \cellcolor{sev!18}25.8
 & \cellcolor{sev!20}45 & \cellcolor{sev!19}43 & \cellcolor{sev!20}45
 & \cellcolor{sev!12}62.6 & \cellcolor{sev!12}64.0 & \cellcolor{sev!18}67.0
 & 97.2 & 97.2 & 99.4 \\
\addlinespace[2pt]
 & Random 5\%
 & \cellcolor{sev!60}86.0 & \cellcolor{sev!69}98.4 & 4.6
 & \cellcolor{sev!25}56 & \cellcolor{sev!47}105 & \cellcolor{sev!6}14
 & \cellcolor{sev!60}14.0 & \cellcolor{sev!69}1.6 & 93.2
 & 4.6 & 5.4 & 7.5 \\
 & Random 10\%
 & \cellcolor{sev!58}82.8 & \cellcolor{sev!69}98.4 & \cellcolor{sev!47}67.8
 & \cellcolor{sev!22}49 & \cellcolor{sev!45}101 & \cellcolor{sev!21}47
 & \cellcolor{sev!58}17.2 & \cellcolor{sev!69}1.6 & \cellcolor{sev!47}30.0
 & 9.4 & 10.2 & 12.5 \\
 & Random 50\%
 & \cellcolor{sev!56}80.0 & \cellcolor{sev!70}99.5 & \cellcolor{sev!21}30.0
 & \cellcolor{sev!23}52 & \cellcolor{sev!61}136 & \cellcolor{sev!18}41
 & \cellcolor{sev!56}20.0 & \cellcolor{sev!70}0.5 & \cellcolor{sev!21}67.8
 & 12.1 & 11.5 & 14.6 \\
\midrule
\multirow{4}{*}{Imagenette}
 & Class
 & \cellcolor{sev!27}38.5 & \cellcolor{sev!27}38.9 & \cellcolor{sev!58}83.5
 & \cellcolor{sev!24}53 & \cellcolor{sev!22}48 & \cellcolor{sev!15}34
 & \cellcolor{sev!27}61.0 & \cellcolor{sev!27}61.0 & \cellcolor{sev!58}16.0
 & 100.0 & 99.9 & 100.0 \\
\addlinespace[2pt]
 & Random 5\%
 & \cellcolor{sev!20}29.1 & \cellcolor{sev!25}36.3 & \cellcolor{sev!47}67.0
 & \cellcolor{sev!17}37 & \cellcolor{sev!21}46 & \cellcolor{sev!4}8
 & \cellcolor{sev!20}70.1 & \cellcolor{sev!25}63.6 & \cellcolor{sev!47}32.9
 & 5.5 & 5.0 & 5.6 \\
 & Random 10\%
 & \cellcolor{sev!35}50.7 & \cellcolor{sev!27}39.0 & \cellcolor{sev!66}93.7
 & \cellcolor{sev!23}52 & \cellcolor{sev!48}106 & \cellcolor{sev!17}37
 & \cellcolor{sev!35}48.5 & \cellcolor{sev!27}60.9 & \cellcolor{sev!66}6.2
 & 10.4 & 10.4 & 9.9 \\
 & Random 50\%
 & \cellcolor{sev!59}84.8 & \cellcolor{sev!32}45.6 & \cellcolor{sev!67}95.6
 & \cellcolor{sev!30}66 & \cellcolor{sev!35}78 & \cellcolor{sev!14}32
 & \cellcolor{sev!59}14.3 & \cellcolor{sev!32}54.3 & \cellcolor{sev!67}4.4
 & 13.2 & 12.3 & 12.3 \\
\bottomrule
\end{tabular}
\end{table*}

\subsection{Loss landscapes}\label{appendix:sec_landscape}
\begin{figure*}[!t]
  \centering
  \includegraphics[width=\textwidth]{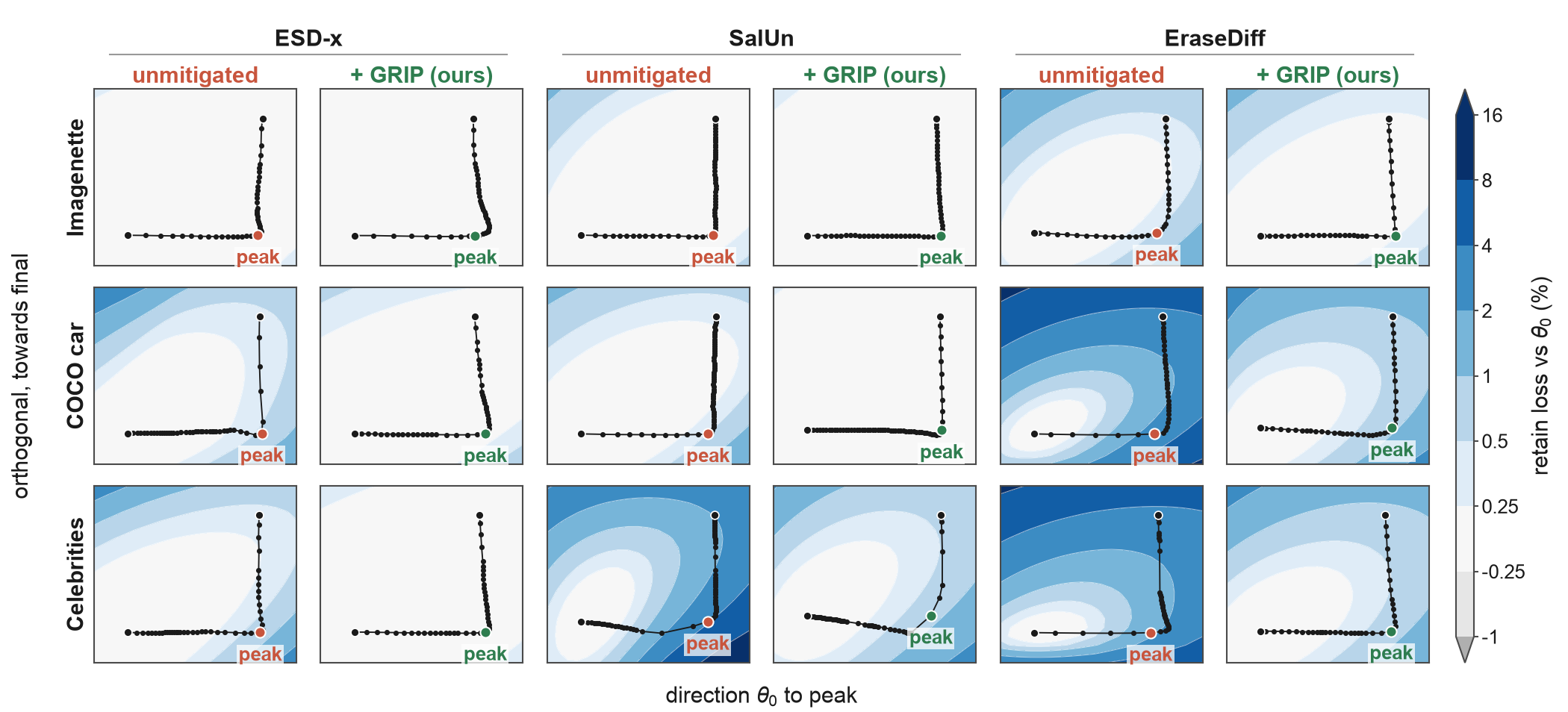}
  \caption{\textbf{Across SD1.5 methods and scenarios, GRIP keeps the trajectory in regions of lower or equal retain loss.} Retain denoising loss relative to $\theta_0$, in \% on a shared non-linear color scale. Each panel shows the 2D slice through $\theta_0$, the peak of retain FID and the final checkpoint of its run (\cref{appendix:sec_landscape}). Column pairs: ESD-x, SalUn and EraseDiff, each without (unmitigated, red peak) and with GRIP (ours, green peak). Rows: Imagenette (church), COCO (car) and celebrities. Horizontal axis: direction from $\theta_0$ to the peak. Vertical axis: orthogonal direction towards the final checkpoint. Dots: checkpoints projected onto the plane. Each panel is normalized by its own peak, so distances are not comparable across panels.}
  \label{fig:landscape_grid}
\end{figure*}

\paragraph{Construction.} Each panel of \cref{fig:landscape_grid} shows the retain denoising loss on a 2D slice of weight space through three checkpoints of one SD1.5 run. These are the original model $\theta_0$, the checkpoint with the highest retain FID (peak) and the final checkpoint. The horizontal axis points from $\theta_0$ to the peak, and the vertical axis is the orthogonal direction towards the final checkpoint. Each panel is normalized by its own peak, so distances in weight space are not comparable across panels. The paths are projections onto the plane. All panels use training seed 42.

\paragraph{Retain loss.} The loss is the model's own denoising loss on a fixed probe of 128 real retain images, taken from the FID references. They come from the nine non-church classes for Imagenette, and are car-free COCO scenes for COCO and celebrities. We draw the images round-robin over concepts, so classes are nearly balanced and no image is used twice. Each image is center-cropped and resized to 512\,px like the FID references, and paired with its own retain caption. Each clean latent is the VAE posterior mean, encoded once. For each image and each timestep $s\in\{100,500,900\}$ of the DDPM schedule, we draw one Gaussian noise $\epsilon$ from a fixed seed and reuse it at every grid point and checkpoint. The surface therefore has no sampling noise, and its differences come only from the parameters. The loss $\hat{\mathcal{L}}_{\text{gen}}(\theta)$ is a fixed-sample, per-element estimate of \cref{eq:gen_loss}. It is the mean squared error of the $\epsilon$-prediction from the noised latent, the timestep and the CLIP text embedding, averaged over images, the three timesteps (equal weights) and latent elements. We plot $100\,(\hat{\mathcal{L}}_{\text{gen}}(\theta)/\hat{\mathcal{L}}_{\text{gen}}(\theta_0)-1)$, \ie, the loss relative to $\theta_0$ in \%, on a $21\times21$ grid in the plane and at every saved checkpoint (dots).

\paragraph{GRIP stays in regions of lower or equal retain loss.} The slice around the GRIP trajectory is lighter than without GRIP in 8 of the 9 settings. It is about equal in the ninth, ESD-x on Imagenette, where both are nearly flat. The difference is largest where the gap is deepest. EraseDiff on COCO and celebrities are the settings with the largest mean MT-FID on SD1.5, 127.8 and 195.1 over three seeds (\cref{tab:gen}), while the panels show seed 42. Without GRIP, they reach their peak in the darkest regions of the grid, and so does SalUn on celebrities. With GRIP, the same settings stay in light regions. In all 18 panels, the projected path moves along the orthogonal direction after the peak rather than back along the axis towards $\theta_0$. However, the slice is only a coarse view of the gap. For ESD-x on Imagenette, both arms stay within $\pm0.25\%$, although the unmitigated runs reach a mean MT-FID of 18.3. A gap in FID therefore does not always appear as a rise of this retain loss.

\section{Classifier unlearning}\label{appendix:sec_cls}
This section details the classifier study reported in the main paper (\cref{sec:exp_gap,fig:scrub_curves}) and provides the full stability-gap metrics for both methods, without and with GRIP (\cref{tab:cls_gap_metrics,tab:cls_grip}).

\subsection{Setup}\label{appendix:sec_cls_setup}
\paragraph{Original models.}
On CIFAR-100~\cite{krizhevsky2009learning}, ResNet-18 and ResNet-50~\cite{he2016deep} use the public Hugging Face checkpoints \url{https://huggingface.co/edadaltocg/resnet18_cifar100} and \url{https://huggingface.co/edadaltocg/resnet50_cifar100}, respectively. Both models were trained from scratch using SGD on 32\,px inputs, with a $3\times3$ first convolution and no max pooling. Training used a learning rate of 0.1, momentum 0.9, weight decay $5\cdot10^{-4}$, batch size 128, 300 epochs, and a cosine learning-rate schedule. Data augmentation is not reported. Their reported test accuracies are 79.26\% and 80.93\%, corresponding to test errors of 20.7\% and 19.1\%, respectively, which serve as the reference for UA in \cref{sec:exp_gap}.

ViT-B/16~\cite{dosovitskiy2021image} uses the public Hugging Face checkpoint \url{https://huggingface.co/pkr7098/cifar100-vit-base-patch16-224-in21k} (commit aa70da1), fine-tuned on CIFAR-100 at 224\,px from \texttt{google/vit-base-patch16-224-in21k}. Fine-tuning used Adam with a learning rate of $2\cdot10^{-5}$, a linear schedule, batch size 8, and 10 epochs. Its reported evaluation accuracy is 92.6\%.

On Imagenette, all three backbones use torchvision ImageNet-1k weights: ResNet-18 V1, ResNet-50 V2, and ViT-B/16 V1, with the corresponding weight preprocessing at 224\,px. We restrict the original 1000-class head to the ten Imagenette classes without further training.

\paragraph{Forget sets and evaluation.}
\emph{Class deletion} removes all training images belonging to one class (index 0), with five seeds per setting. The class-deletion row of \cref{fig:scrub_curves} reports the mean and range across these five runs. Retain accuracy is measured on the test images belonging to the retained classes.

\emph{Random forgetting} removes a stratified random subset comprising 5, 10, or 50\% of the training set, with five seeds (2022--2026) per setting. Retain accuracy is measured on the remaining training images. SalUn on the CIFAR-100 ResNets uses the entire retained training set. In the other settings, we use a random subset of 5,000 retained images determined by the run's seed, except for Imagenette at 50\% forgetting, where all 4,734 retained images are used.

Retain accuracy is evaluated after every optimizer step using top-1 accuracy, with the model in evaluation mode and without augmentation. Step 0 defines $a_0$. Unlearning itself also uses no augmentation, and BatchNorm layers are not frozen. All runs start from the same trained checkpoint, with the seed controlling the forget subset, batch order, and SalUn's random labels.

\begin{table}[!t]
\centering
\scriptsize
\setlength{\tabcolsep}{2.5pt}
\caption{\textbf{Hyperparameters for classifier unlearning.} R-18 and R-50 denote ResNet-18 and ResNet-50, respectively, and ViT denotes ViT-B/16. Slash-separated values correspond to 5, 10, and 50\% random forgetting, in that order; class deletion uses the hyperparameters of 10\% random forgetting. For SCRUB, we report the optimizer and learning rate, and the forget-batch size; all runs use 150 optimizer steps (see \cref{appendix:sec_cls_setup} for shared settings). For SalUn, we report the learning rate, batch size, saliency-mask fraction, and number of optimizer steps.}
\label{tab:cls_hparams}
\begin{tabular}{@{}llllllr@{}}
\toprule
 & & \multicolumn{2}{c}{SCRUB} & \multicolumn{3}{c}{SalUn} \\
\cmidrule(lr){3-4}\cmidrule(lr){5-7}
Backbone & Forget & Optimizer, lr & Batch & lr & Batch, mask & Steps \\
\midrule
\multicolumn{7}{@{}l}{\textit{CIFAR-100}}\\
R-18 & 5\% & SGD 5e-4 & 64 & 0.01 & 256, 0.5 & 400 \\
     & 10\% & SGD 5e-4 & 128 & 0.01 & 256, 0.3 & 800 \\
     & 50\% & SGD 5e-4 & 512 & 0.005 & 256, 0.5 & 800 \\
R-50 & 5\% & SGD 5e-4 & 64 & 0.01 & 256, 0.5 & 400 \\
     & 10\% & SGD 5e-4 & 128 & 0.01 & 256, 0.5 & 350 \\
     & 50\% & SGD 5e-4 & 512 & 0.01 & 256, 0.5 & 200 \\
ViT  & 5\% & Adam 2.5e-5 & 64 & 0.005 & 256, 0.5 & 400 \\
     & 10\% & Adam 1e-4 & 128 & 0.005 & 256, 0.5 & 350 \\
     & 50\% & Adam 2.5e-5 & 512 & 0.005 & 256, 0.5 & 200 \\
\midrule
\multicolumn{7}{@{}l}{\textit{Imagenette}}\\
R-18 & all & Adam 1e-4 & 64 / 64 / 512 & 0.01 & 256, 0.5 & 300 \\
R-50 & all & Adam 5e-4 & 64 / 64 / 512 & 0.01 & 32 / 32 / 64, 0.5 & 300 \\
ViT  & 5, 10\% & Adam 5e-5 & 64 & 0.01 & 256, 0.5 & 300 \\
     & 50\% & Adam 1e-4 & 512 & 0.01 & 256, 0.5 & 600 \\
\bottomrule
\end{tabular}
\end{table}

\paragraph{Unlearning hyperparameters.}
We start from the hyperparameters reported by the authors of each method. \Cref{tab:cls_hparams} lists those used in each setting. Class deletion uses the configuration of 10\% random forgetting. In all cells, SCRUB uses, in its own notation, $\gamma=1$, $\alpha=0.5$, $\beta=0$, distillation temperature 2, one max (ascent) epoch, retain batch size 128, weight decay $5\cdot10^{-4}$, momentum 0.9 (with SGD), and a constant learning rate. Each SCRUB run comprises 150 optimizer steps in total, counting both ascent and descent steps. SalUn computes its saliency mask once before unlearning, selecting the top fraction of weights by the magnitude of the summed gradient of the negative cross-entropy on the forget set. Each step minimizes a single cross-entropy over a mixed batch of forget images assigned random labels and retain images with their original labels, without separate loss weights. SalUn uses SGD with momentum 0.9 and weight decay $5\cdot10^{-4}$, with 200--800 optimizer steps depending on the setting (\cref{tab:cls_hparams}).


\begin{table*}[!t]
\centering
\scriptsize
\setlength{\tabcolsep}{4.5pt}
\renewcommand{\arraystretch}{1.05}
\caption{\textbf{GRIP on classifiers.} SalUn and SCRUB with GRIP, in the layout and shading of \cref{tab:cls_gap_metrics}, which gives MTF, GW, MRP and UA without GRIP and explains the abbreviations. UA: unlearning accuracy at the end of unlearning (\cref{sec:exp_gap}). Mean over five seeds.}
\label{tab:cls_grip}
\begin{tabular}{@{}ll@{\hspace{8pt}}*{3}{r}@{\hspace{11pt}}*{3}{r}@{\hspace{11pt}}*{3}{r}@{\hspace{11pt}}*{3}{r}@{}}
\toprule
& & \multicolumn{3}{c}{\cellcolor{hdr}MTF (pp) $\downarrow$}
  & \multicolumn{3}{c}{\cellcolor{hdr}GW (steps) $\downarrow$}
  & \multicolumn{3}{c}{\cellcolor{hdr}MRP (\%) $\uparrow$}
  & \multicolumn{3}{c}{\cellcolor{hdr}UA (\%) $\uparrow$} \\
\cmidrule(lr){3-5}\cmidrule(lr){6-8}\cmidrule(lr){9-11}\cmidrule(lr){12-14}
Dataset & Forget set & R-18 & R-50 & ViT & R-18 & R-50 & ViT & R-18 & R-50 & ViT & R-18 & R-50 & ViT \\
\midrule
\multicolumn{14}{@{}l}{\emph{SalUn + GRIP}}\\
\addlinespace[1pt]
\multirow{4}{*}{CIFAR-100}
 & Class & 0.7 & 0.6 & 3.1 & 0 & 0 & \cellcolor{sev!6}13 & 78.7 & 80.7 & 89.6 & 98.4 & 98.9 & 92.4 \\
\addlinespace[2pt]
 & Random 5\% & 1.0 & 0.1 & 0.3 & 0 & 0 & 0 & 99.0 & 99.8 & 97.5 & 52.6 & 33.2 & 6.8 \\
 & Random 10\% & 0.2 & 0.6 & 0.1 & 0 & 0 & 0 & 99.8 & 99.4 & 97.7 & 43.7 & 28.5 & 7.4 \\
 & Random 50\% & \cellcolor{sev!4}6.0 & 3.4 & 1.4 & \cellcolor{sev!11}24 & \cellcolor{sev!7}16 & 1 & \cellcolor{sev!4}96.9 & 96.5 & 96.4 & 12.4 & 12.1 & 14.1 \\
\addlinespace[3pt]
\multirow{4}{*}{Imagenette}
 & Class & 0.6 & 0.1 & 0.1 & 0 & 0 & 0 & 98.9 & 99.8 & 99.4 & 93.6 & 91.8 & 96.3 \\
\addlinespace[2pt]
 & Random 5\% & 0.1 & 0.4 & 2.4 & 0 & 0 & \cellcolor{sev!8}17 & 99.0 & 99.6 & 97.5 & 64.1 & 9.8 & 30.8 \\
 & Random 10\% & 0.4 & 0.9 & 3.1 & 0 & 0 & 4 & 98.7 & 99.1 & 96.8 & 55.1 & 10.8 & 66.8 \\
 & Random 50\% & \cellcolor{sev!4}5.9 & 0.3 & \cellcolor{sev!4}6.2 & \cellcolor{sev!6}13 & 0 & \cellcolor{sev!12}27 & \cellcolor{sev!4}93.2 & 99.5 & \cellcolor{sev!4}93.7 & 34.0 & 10.5 & 73.9 \\
\midrule
\multicolumn{14}{@{}l}{\emph{SCRUB + GRIP}}\\
\addlinespace[1pt]
\multirow{4}{*}{CIFAR-100}
 & Class & 2.2 & 3.1 & 3.5 & 3 & 7 & \cellcolor{sev!7}15 & 77.2 & 78.1 & 89.3 & 96.6 & 97.0 & 100.0 \\
\addlinespace[2pt]
 & Random 5\% & 0.1 & 0.2 & 0.4 & 0 & 0 & 0 & 99.8 & 99.8 & 97.4 & 5.0 & 5.2 & 7.6 \\
 & Random 10\% & 1.6 & 0.3 & \cellcolor{sev!13}19.0 & 1 & 0 & \cellcolor{sev!9}20 & 98.4 & 99.6 & \cellcolor{sev!13}78.8 & 10.1 & 9.8 & 13.6 \\
 & Random 50\% & 1.4 & 1.5 & 3.2 & 1 & 1 & 5 & 98.5 & 98.4 & 94.6 & 12.3 & 10.9 & 14.1 \\
\addlinespace[3pt]
\multirow{4}{*}{Imagenette}
 & Class & 1.1 & 0.8 & 0.1 & 0 & 0 & 0 & 98.4 & 99.2 & 99.4 & 100.0 & 100.0 & 99.4 \\
\addlinespace[2pt]
 & Random 5\% & \cellcolor{sev!4}6.1 & \cellcolor{sev!6}8.4 & 1.0 & \cellcolor{sev!4}9 & \cellcolor{sev!6}14 & 0 & \cellcolor{sev!4}93.4 & \cellcolor{sev!6}91.5 & 98.5 & 7.2 & 5.8 & 5.1 \\
 & Random 10\% & 4.4 & 0.6 & \cellcolor{sev!5}7.5 & 7 & 0 & \cellcolor{sev!4}9 & 95.1 & 99.4 & \cellcolor{sev!5}92.0 & 10.8 & 10.1 & 11.1 \\
 & Random 50\% & 2.9 & 1.4 & 3.6 & 3 & 1 & 4 & 96.6 & 98.5 & 95.9 & 13.9 & 12.4 & 12.8 \\
\bottomrule
\end{tabular}
\end{table*}

\subsection{Stability-gap metrics}\label{appendix:sec_cls_gap_metrics}
MTF exceeds $\tau=1.3$\,pp in every one of the 48 cells (\cref{tab:cls_gap_metrics}). Two methods, two datasets, four forget sets and three backbones give these cells. MTF, GW and MRP are defined in \cref{appendix:sec_gap_metrics}. Under SCRUB, MTF ranges from 4.6 to 99.5\,pp and is at least 50\,pp in 13 of 24 cells. Its GW ranges from 8 to 136 steps, and MRP falls to 0.5\% for ResNet-50 on CIFAR-100 with 50\% forgetting. Under SalUn, MTF is lower than under SCRUB in 22 of 24 matched cells and ranges from 1.9 to 83.9\,pp. For SalUn, the 50\% forget set gives the largest MTF for every backbone and dataset. Yet at the run lengths of \cref{tab:cls_hparams}, all 180 random-forgetting curves of both methods end within $\tau$ of $a_0$ (\cref{tab:tau}c). An endpoint evaluation of retain accuracy therefore does not reveal the drops of random forgetting. Of the 60 class-deletion curves, 53 also end within $\tau$, all 30 of SCRUB and 23 of the 30 of SalUn.

\subsection{GRIP on classifiers}\label{appendix:sec_cls_grip}
On classifiers, GRIP uses the same gradient-balancing procedure as in the generative experiments, but matches the logits on sampled images to those of the frozen original classifier. This requires neither noise nor conditioning prompts.

\paragraph{Distillation term.}
GRIP matches the student logits to those of the frozen original model $\theta_0$, from which unlearning starts. The distillation term is the batch-averaged squared $\ell_2$ distance over all classes:
$\mathcal{L}_d=\frac{1}{B}\sum_{b}\|f_\theta(x_b)-f_{\theta_0}(x_b)\|_2^2$,
where $f$ returns the logits. For SCRUB, $\theta_0$ is its own teacher, a copy of the starting model. Both the student and teacher are in evaluation mode when computing this term, so BatchNorm uses running statistics without updating them and dropout is disabled.

\paragraph{Retain data.}
Each update samples $B=128$ images with replacement from the retained training images. The retain pool excludes forget and test images, as well as the images used to evaluate retain accuracy, except in settings where retain accuracy is evaluated on the entire retained training set (\cref{appendix:sec_cls_setup}). In these cases, the retain pool coincides with that training set, which is also used by the base method. The sampled images are unaugmented and use the evaluation preprocessing. As in the generative experiments, the sampling randomness comes from a separate random stream, preserving the base method's data order and SalUn's random labels across paired runs.

\paragraph{Gradient balancing and integration.}
GRIP uses the same gradient-balancing scheme as in the generative experiments (\cref{eq:combine,alg:grip}), with $\beta=0.9$ and norms computed over all trained parameters. The optimizer, learning rate, and schedule remain those of the base method (\cref{tab:cls_hparams}). For SalUn, the saliency mask is applied to both gradients before computing their norms, and the update uses the masked combined gradient, so GRIP affects only the weights selected by the mask. For SCRUB, GRIP is applied to both the forget-set ascent steps and retain-set descent steps, using a single running norm $\bar N_u$ across both.

\paragraph{Results.} GRIP lowers MTF in all 48 cells (\cref{tab:cls_grip} vs.\ \cref{tab:cls_gap_metrics}). In 25 of them, GW is 0: retain accuracy never drops more than $\tau=1.3$\,pp below $a_0$ in any seed. Across all cells but one, MTF with GRIP is at most 8.4\,pp. The exception is SCRUB with ViT-B/16 on CIFAR-100 at 10\% forgetting (19.0\,pp, against 67.8\,pp without GRIP). Final UA is within 3\,pp of that without GRIP in 45 of the 48 cells and higher in the other three.

\clearpage